\pdfoutput=1
\documentclass[10pt,journal,compsoc]{IEEEtran}

\usepackage[T1]{fontenc}
\usepackage{amsmath,amssymb}
\usepackage[nocompress]{cite}
\usepackage{graphicx}
\usepackage{booktabs,array,xcolor}
\usepackage{placeins}
\usepackage{enumitem}
\usepackage[hidelinks]{hyperref}

\newcommand{\method}{\mbox{S-GRS}}

\begin{document}

\title{Cross-Geometry Supervised Projection Learning for CT in Generalized Radon Space}
\author{Hanze Liu, Hui Lin, Qi Xie, and Deyu Meng}

\IEEEtitleabstractindextext{%
\begin{abstract}
Computed tomography (CT) reconstructs internal object structures from X-ray projections and is widely used in medical imaging and industrial inspection.
CT systems employ diverse geometries---such as parallel-beam, fan-beam, and static CT---within which supervised deep networks have become a powerful tool for restoring sparse or noisy projections.
However, these networks treat sinograms as regular view--detector images tied to one geometry; because they compute on grid positions rather than physical ray paths, a trained model can neither convert projections across geometries nor fuse multi-geometry measurements, hindering model reuse and joint learning across heterogeneous scanners.
Generalized Radon Space (GRS) offers a geometry-independent coordinate domain by identifying every ray by its direction and offset, yet projections mapped into GRS form irregular ray sets that standard grid-based networks cannot directly process.
Building on this ray-domain representation, we propose \method{}, a supervised framework that learns a shared cross-geometry projection predictor directly in GRS.
Without regridding or per-object optimization, \method{} encodes irregular observed rays via continuous convolution and predicts arbitrary target rays through local coordinate-based querying.
Because geometry enters only through ray coordinates, within-geometry completion, cross-geometry conversion, and multi-geometry fusion share one observation-to-query interface, and the differentiable predictor supports end-to-end training with downstream reconstruction networks.
To our knowledge, \method{} is the first dataset-level supervised framework that converts and fuses projections among parallel-beam, fan-beam, and static CT using a single feed-forward architecture.
Experiments across these geometries show that \method{} achieves lower projection errors than regular-grid supervised networks and higher reconstruction quality than per-object GRS fitting, reducing test-time estimation from about ten minutes to under a second per image.
End-to-end joint training with a reconstruction network further raises PSNR by up to 2.3\,dB.
Notably, a trained model generalizes without retraining to unseen input view counts, and one checkpoint per target geometry handles seven single- and multi-geometry input combinations while transferring to an unseen target geometry without fine-tuning.
Our code is available at \url{https://github.com/liuhanze623/S-GRS}.
\end{abstract}
\begin{IEEEkeywords}
Computed tomography, projection completion, Generalized Radon Space,
cross-geometry conversion, supervised learning, continuous convolution.
\end{IEEEkeywords}}

\maketitle
\IEEEdisplaynontitleabstractindextext

\section{Introduction}
\label{sec:introduction}

\IEEEPARstart{C}{omputed} tomography (CT) reconstructs the internal structure of an object from X-ray projection measurements and is widely used in medical imaging~\cite{kak1988principles} and industrial inspection~\cite{dechiffre2014industrial}.
To meet varying requirements on scanning speed, coverage, and hardware design, modern CT systems have evolved diverse acquisition geometries, ranging from parallel-beam and fan-beam scanning to static CT built from distributed source arrays~\cite{spronk2021stationary}.
Whichever geometry is used, practical constraints on acquisition time, radiation dose, and sampling budgets often leave the measured projections sparse or noisy, degrading the reconstructed images.
Supervised deep learning has achieved remarkable success in addressing this challenge: convolutional networks and Transformers learn priors from paired training data and, in a single forward pass, restore projections~\cite{guo2023interpolation}, suppress reconstruction artifacts~\cite{jin2017deep}, or jointly process the projection and image domains~\cite{wang2021dudotrans,adler2018primaldual}, attracting widespread research attention~\cite{mccann2017review,lin2026overview}.

\begin{figure*}[t]
    \setlength{\abovecaptionskip}{1pt}
    \centering
    \includegraphics[width=\textwidth]{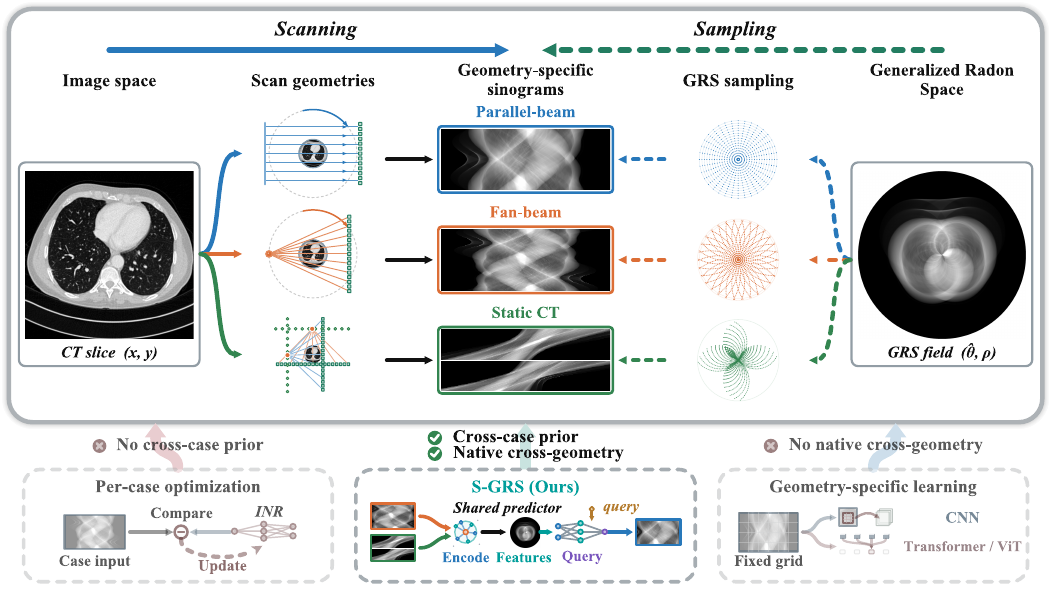}
    \caption{Projection representation in GRS and the motivation for \method{}.
    Top: parallel-beam, fan-beam, and static CT produce different sinogram arrangements, but their measurements are different samplings of the same GRS field of a given object.
    Bottom: per-case INR optimization fits each object (case) separately and learns no cross-case prior (left), whereas geometry-specific supervised networks learn across cases but operate on a fixed view--detector grid without a native cross-geometry interface (right).
    \method{} (middle) learns one predictor across cases that encodes the observed rays in GRS and queries target-ray values; in the illustration, fan-beam and static-CT measurements of the same object are encoded together and queried as a parallel-beam sinogram, with colors following the geometries in the top row.}
    \label{fig:intro_paradigms}
\end{figure*}

Whenever these models process projections, however, they treat sinograms as regular view--detector images tied to a single acquisition geometry (Fig.~\ref{fig:intro_paradigms}, bottom right).
Their convolution kernels, attention windows, and positional encodings all operate on grid positions rather than on the physical X-ray paths that each entry measures.
Because the physical ray measured by each grid entry depends on the scanner configuration, the same grid position corresponds to a different ray once the acquisition geometry changes; even between scanners of the same type, differences in view count, detector spacing, or source--detector distance change this correspondence.
Furthermore, non-circular designs such as static CT with linear source arrays do not even produce the regular view--detector grid that these networks assume.
What a trained network learns is therefore a set of relations between grid positions of one geometry, not between physical rays.
Yet practical CT scenarios increasingly demand capabilities that cross geometries: converting projections into a target geometry to leverage its mature reconstruction algorithms and networks, fusing complementary scans of the same object acquired in different geometries, and pooling data from heterogeneous scanners to train a single shared model.
A model bound to a single projection grid cannot provide these capabilities on its own, hindering model reuse and joint learning across diverse CT systems.

Existing routes that extend such models across geometries still confine them to scanner-specific grids.
Classical rebinning resamples the measured projections onto the grid of a target geometry before applying a network trained for that geometry~\cite{kak1988principles}; because rays from two geometries rarely coincide, the network receives interpolated values instead of the actual measurements and inherits the interpolation error.
Learned alternatives either derive a network from the analytic conversion between one fixed pair of geometries~\cite{syben2019precision,syben2020known} or condition a network on the scanning parameters of a single geometry family~\cite{xia2021pdf,yang2025hyperfed,wang2026fmiradonmap}; both still compute on prescribed sinogram grids and cannot flexibly convert or fuse projections across distinct geometry types.
Crossing geometries without resampling or geometry-specific design therefore calls for a coordinate system shared by all geometries, in which every measurement retains the physical identity of its ray.

Fortunately, Generalized Radon Space (GRS)~\cite{linGRS} provides such a coordinate system.
Instead of indexing measurements by scanner-specific sinogram positions, GRS identifies each ray by its continuous physical direction and radial offset, viewing parallel-beam, fan-beam, and static CT acquisitions as different samplings of the same continuous field of line integrals (Fig.~\ref{fig:intro_paradigms}, top).
Each acquisition geometry corresponds to an invertible, continuous mapping between its measurement coordinates and this shared ray domain, where nearby coordinates correspond to physically similar rays regardless of which scanner acquired them.
Consequently, completing a sparse scan, converting measurements into another geometry, and fusing scans from multiple geometries all reduce to estimating this continuous field at requested target rays.
Lin et al.~\cite{linGRS} realized this estimation by fitting an implicit neural representation (INR) to the measurements of each object (Fig.~\ref{fig:intro_paradigms}, bottom left) and demonstrated within-geometry completion, cross-geometry querying, and multi-geometry joint fitting that outperforms single-geometry baselines.

A shared ray coordinate, however, does not by itself enable cross-geometry supervised learning; two obstacles remain.
(1) Existing estimators of this continuous field rely on per-object fitting.
In both the GRS solver~\cite{linGRS} and projection-domain INRs such as CoIL~\cite{sun2021coil}, the network weights are optimized separately on each test object's measurements and therefore encode only that object's projection field rather than a shared rule mapping observations to target projections.
As a result, regularities shared across objects go unused, and every new slice requires iterative optimization taking roughly ten minutes in our experiments.
Because their predictions come from an optimization loop rather than a feed-forward function, these solvers also cannot be trained end to end with downstream reconstruction networks.
(2) Standard supervised architectures cannot directly operate on GRS ray samples.
Convolution kernels and attention windows gather neighbors on regular grids, whereas projections mapped into GRS form irregular ray sets whose sampling pattern differs from one geometry to another (Fig.~\ref{fig:intro_paradigms}, top).
Static CT and multi-geometry unions have no grid structure at all, and regridding them onto a regular array reintroduces the interpolation error of rebinning.
Cross-geometry supervised projection learning therefore requires a dataset-level, feed-forward predictor that operates directly on irregular observed rays in GRS and outputs projection values at arbitrary target rays.

To meet this requirement, we propose \method{}, a supervised framework that learns one projection predictor across a training dataset and applies it directly to the observed rays of each new object in GRS (Fig.~\ref{fig:intro_paradigms}, middle).
For obstacle (1), object-specific information enters the predictor only through its input, the coordinates and values of the observed rays, while the network parameters are learned across training objects and kept fixed at test time; a new object therefore needs no fitting of its own, its target projections follow from a single forward pass in under a second, and the whole predictor can be trained end to end with downstream reconstruction networks.
For obstacle (2), the encoder gathers each observed ray's neighbors by their distance in GRS rather than by array index and aggregates them with a continuous convolution~\cite{wang2018pccn,wu2019pointconv,fey2018splinecnn,thomas2019kpconv}, whose kernel is a function of the relative ray coordinates and thus applies to any sampling pattern.
Inspired by the basis-expanded filter parameterization of Xie et al.~\cite{xie2023fourier}, we construct this kernel by expanding it over fixed cardinal-spline basis functions with learnable channel matrices.
A local implicit decoder, following the coordinate-query principle of LIIF~\cite{chen2021liif}, then predicts the value at any target ray from its encoded neighbors as a learned correction to an inverse-distance-weighted estimate of their measurements~\cite{shepard1968idw}.
Because the acquisition geometry enters only through ray coordinates, within-geometry completion, cross-geometry conversion, and multi-geometry fusion become the same operation and differ only in which rays are observed and which are queried.

The main contributions are as follows:
\begin{enumerate}[label=\arabic*), leftmargin=1.7em, labelsep=0.4em, itemsep=0.3em, topsep=0.3em]
    \item We formulate cross-geometry CT projection learning as supervised prediction from observed rays to target rays in GRS and propose \method{}, which, to our knowledge, is the first dataset-level supervised framework that converts and fuses projections among parallel-beam, fan-beam, and static CT with a single feed-forward architecture, without rebinning or geometry-specific network design. It gives a trained model the capabilities that grid-based supervised networks cannot provide on their own: converting measurements into another geometry, combining scans acquired in different geometries, and learning from data pooled across heterogeneous scanners.
    \item We design a GRS encoder--decoder that processes irregular observed rays directly, combining a cardinal-basis continuous convolution over neighboring rays with a measurement-anchored local implicit decoder. It applies to any sampling pattern, including static CT and multi-geometry unions, without resampling the observations onto a grid, and, being feed-forward and differentiable, it can be trained end to end with downstream reconstruction networks.
    \item We evaluate \method{} on within-geometry completion, cross-geometry conversion, and multi-geometry fusion across parallel-beam, fan-beam, and static CT, where it achieves lower projection errors than regular-grid supervised networks and consistently higher reconstruction quality than per-object GRS fitting, with under a second of inference per image. A trained model generalizes without retraining to unseen input view counts (leading regular-grid baselines by up to 4.4\,dB), one checkpoint per target geometry handles seven single- and multi-geometry input combinations and transfers to an unseen target geometry without fine-tuning, and end-to-end training with a reconstruction network adds up to 2.3\,dB in PSNR.
\end{enumerate}

The remainder of this paper is organized as follows.
Section~\ref{sec:related_work} reviews related work, Section~\ref{sec:method} presents \method{}, Section~\ref{sec:experiments} reports the experiments, and Section~\ref{sec:conclusion} concludes the paper.

\section{Related Work}
\label{sec:related_work}

\subsection{CT Reconstruction and Projection Restoration}
\label{subsec:rw_ct_restoration}

Classical analytical algorithms such as filtered backprojection (FBP) and its cone-beam extension~\cite{kak1988principles,feldkamp1984fdk}, as well as handcrafted regularizers like total-variation minimization~\cite{rudin1992tv,sidky2008tv}, degrade under sparse or noisy measurements, motivating learning-based CT restoration.
Supervised networks process information at different stages of reconstruction: image-domain models refine an initial reconstruction, as in FBPConvNet~\cite{jin2017deep} and RED-CNN~\cite{chen2017redcnn}; projection-domain networks restore missing or degraded measurements before reconstruction by synthesizing unmeasured views~\cite{lee2019sinogram}, learning local view--detector interpolation in FCI-Net~\cite{guo2023interpolation}, or adversarial sinogram inpainting in SIN~\cite{zhao2018sin}; dual-domain methods combine sinogram restoration with image recovery via Transformer~\cite{vaswani2017attention} modeling, as in DuDoTrans~\cite{wang2021dudotrans} and DDPTransformer~\cite{li2022ddptransformer}; and unrolled networks such as Learned Primal-Dual~\cite{adler2018primaldual} embed the forward and adjoint operators into learned iterative updates~\cite{monga2021unrolling}.
All of these models operate on the view--detector array of a single acquisition geometry or on images reconstructed from it; the regular-grid baselines in our experiments (FCI-Net, SIN, DDPTransformer, and DuDoTrans) belong to this family.
Our work sits in the projection-domain line, outputting target-ray values with image reconstruction as a downstream step.

Recent studies broaden parameter sharing across diverse CT conditions.
UniSino~\cite{ai2025unisino} learns projection-domain standardization through a latent diffusion model built on a sinogram variational autoencoder, CTO~\cite{datta2025cto} learns a dual-domain reconstruction operator supporting multiple sampling rates without retraining, and GLIMPSE~\cite{khorashadizadeh2025glimpse} reconstructs each pixel from the measurements whose rays pass through its local neighborhood for out-of-distribution robustness.
Although these methods expand the range of degradations, sampling rates, or data distributions served by one trained model, they take regular view--detector arrays as input---standardizing sinograms on a prescribed grid or reconstructing images directly---and none of them converts projections between geometry types or fuses measurements acquired in different geometries.

\subsection{Cross-Geometry Projection Modeling and Implicit Representations in CT}
\label{subsec:rw_ct_inr}

Handling measurements across acquisition geometries requires reconciling their incompatible ray parameterizations.
Classical rebinning resamples projections onto a target grid via geometric relations, introducing interpolation errors whenever rays do not coincide~\cite{kak1988principles}; related operator studies replace fixed backprojection interpolation with learnable interpolants~\cite{lin2025cfbp} or express projection operators via basis functions along rays~\cite{haouchat2025raytracing}.
Learned cross-geometry routes also remain tied to scanner-specific arrays: known-operator learning derives networks from analytic rebinning formulas for fixed geometry pairs, such as parallel-to-fan~\cite{syben2019precision} and parallel-to-cone~\cite{syben2020known} conversion, requiring a new derivation for each pair; geometry-conditioned networks encode scanner parameters (view count, detector spacing, and source--detector distances) into embeddings that modulate a shared reconstruction network across multiple settings~\cite{xia2021pdf,yang2025hyperfed,wang2026fmiradonmap}, yet they output reconstructed images rather than converting or fusing projections across geometry types.
In contrast, GRS~\cite{linGRS} decouples ray identity from sinogram indices by mapping rays from different geometries into a shared continuous coordinate domain, enabling within-geometry completion, cross-geometry querying, and multi-geometry fusion within one representation.

Implicit neural representations (INRs) model a signal as a continuous coordinate-to-value neural function~\cite{mildenhall2020nerf,sitzmann2020siren}.
In CT, image-domain INRs map spatial coordinates to attenuation values under the forward projection model, as in SCOPE~\cite{wu2023scope} and its iterative self-prior variant Spener~\cite{tian2025spener}, whereas projection-domain INRs directly map measurement coordinates to projection values, as in CoIL~\cite{sun2021coil} and the INR solver of GRS~\cite{linGRS}.
Because these per-object solvers optimize network weights separately on each test object's measurements, they do not learn a shared cross-object prediction rule.
Joint INR methods partly relax this by capturing shared patterns via Bayesian latent variables~\cite{shi2024jointinr}, but still optimize the initialized network on each new object at test time.
\method{} eliminates test-time optimization altogether: object-specific observations enter solely as network inputs, while shared prediction parameters remain fixed across all test objects.

\subsection{Continuous Convolution and Local Implicit Querying on Irregular Samples}
\label{subsec:rw_continuous_operators}

Processing irregular point distributions requires feature aggregation operators that do not rely on uniform grids.
Point-set networks such as PointNet++~\cite{qi2017pointnetpp} aggregate local neighborhoods with shared MLPs and pooling, whereas continuous convolution parameterizes the kernel as a function of relative coordinates and therefore applies directly to irregular samples.
The kernel is generated by a coordinate MLP in PCCN and PointConv~\cite{wang2018pccn,wu2019pointconv}, or expressed with fixed spatial functions, such as B-spline bases in SplineCNN~\cite{fey2018splinecnn} and kernel points in KPConv~\cite{thomas2019kpconv}.
\method{} adapts continuous convolution to ray neighborhoods in GRS by expanding the kernel over cardinal-spline basis functions following the filter parameterization of Xie et al.~\cite{xie2023fourier}, so that the kernel combines fixed functions of the ray offset with learnable channel matrices.

Local implicit decoding complements observation encoding by predicting values at specified query coordinates.
LIIF~\cite{chen2021liif} combines an image coordinate with nearby encoded features in a shared decoder to produce a continuous image representation, sharing a coordinate-based prediction function across objects while conditioning it on their local content.
Whereas LIIF queries a latent feature grid produced by an image encoder, \method{} gathers query features from irregular ray observations through GRS neighborhoods and predicts each target-ray value as a learned correction to an inverse-distance-weighted estimate of the neighboring measurements~\cite{shepard1968idw}.

\section{Methodology}
\label{sec:method}

\subsection{Preliminaries and Framework Overview}
\label{subsec:method_preliminaries}

\noindent\textbf{Ray Representation in GRS.}
To decouple CT measurements from scanner-dependent detector grids, we represent X-ray projections in GRS~\cite{linGRS}.
A 2D projection line is uniquely defined by its Radon parameters $(\theta,s)$, denoting the normal angle and signed radial distance from the origin.
GRS folds the sign of $s$ into the directional angle, yielding a directional coordinate $\hat\theta\in[0,2\pi)$ and a non-negative radius $\rho=|s|\ge 0$.
Any acquisition geometry then corresponds to a set of sampling positions $(\hat\theta,\rho)$ in this continuous domain.
For neural modeling, rays are embedded into a continuous Euclidean plane via
\begin{equation}
    \mathbf z(\hat\theta,\rho)=\Psi(\rho)\,[\cos\hat\theta,\ \sin\hat\theta]^{\mathsf T},
    \label{eq:grs_embedding}
\end{equation}
where GRS uses $\Psi(\rho)=\sqrt{\rho^2+\varepsilon}$ to prevent central rays ($\rho=0$) from collapsing to a single point.
Under this coordinate system, an object $i$ measured under an arbitrary geometry is represented as an irregular observation set $\mathcal O_i=\{(\mathbf z_j,y_j)\}_{j=1}^{M_i}$, where $\mathbf z_j$ is the embedded ray coordinate and $y_j$ is its projection value.
Measurements and reference projections are standardized with object-level statistics $(\mu_i,\sigma_i)$, denoted by a bar (e.g., $\bar y_j=(y_j-\mu_i)/\sigma_i$), and predictions are mapped back with the same statistics.

\noindent\textbf{Predictive Formulation and Pipeline Overview.}
Given the observations $\mathcal O_i$, the target task (e.g., dense completion or cross-geometry conversion) specifies a set of query ray coordinates $\mathcal Q_i=\{\mathbf z_q\}_{q=1}^{N_i}$.
Instead of optimizing a network per object, we formulate projection estimation as a shared conditional mapping:
\begin{equation}
    \widehat p_i(\mathbf z_q)=F_{\Theta}(\mathcal O_i,\mathbf z_q),
    \qquad \mathbf z_q\in\mathcal Q_i,
    \label{eq:conditional_prediction}
\end{equation}
where the shared parameters $\Theta$ are learned offline across training cases and kept fixed at inference time, while the input $\mathcal O_i$ provides object-specific context.

\begin{figure*}[t]
    \setlength{\abovecaptionskip}{1pt}
    \centering
    \includegraphics[width=\textwidth]{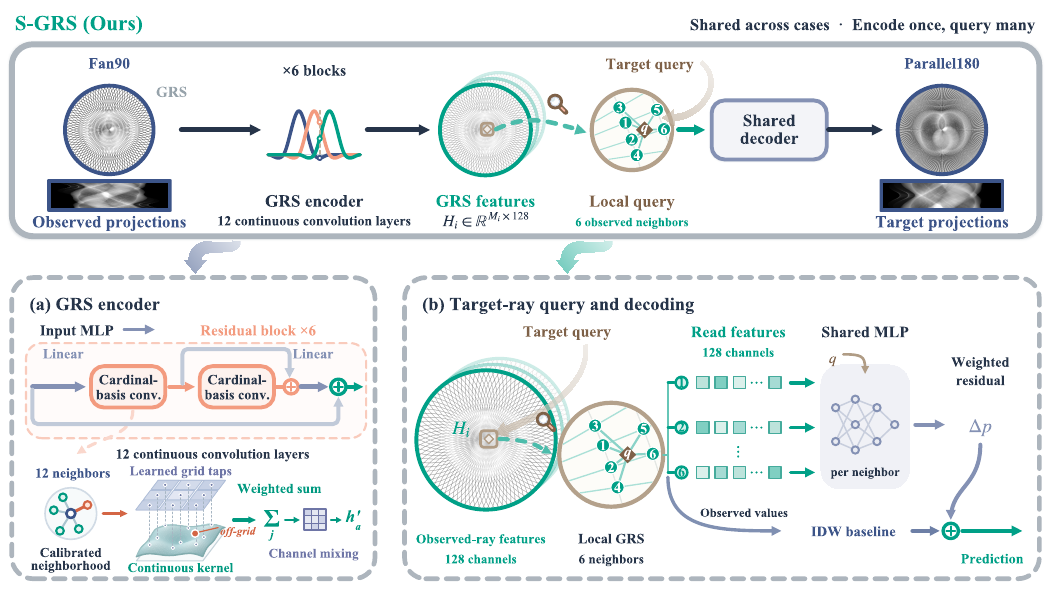}
    \caption{Pipeline overview of \method{}.
    Top: the shared encoder is run once per object on its observed projections (e.g., Fan90) to produce GRS features $H_i\in\mathbb R^{M_i\times128}$; the shared decoder then answers a local target-ray query using these features, producing the target projections (e.g., Parallel180) without re-encoding.
    (a) The encoder projects input features with an MLP, then applies six residual blocks that each project to a bottleneck width, apply two cardinal-basis convolution layers, and project back; within a cardinal-basis convolution layer (bottom), neighbor features in the calibrated neighborhood are aggregated by a weighted sum before a single channel-mixing step produces $\mathbf h'_a$.
    (b) For a target ray, its local GRS neighborhood supplies encoded features from each neighbor; a shared MLP conditioned on the query predicts a weighted residual per neighbor, which is added to an inverse-distance-weighted (IDW) baseline of the same neighbors' observed values to give the final prediction.
    The illustrated Fan90-to-Parallel180 configuration uses six residual blocks (12 cardinal-basis convolution layers), 128-channel features, 12 encoding neighbors, and six query neighbors.}
    \label{fig:method_pipeline}
\end{figure*}

Because rays are identified by physical coordinates rather than array indices, the acquisition geometry enters Eq.~\eqref{eq:conditional_prediction} only through the ray coordinates in $\mathcal O_i$ and $\mathcal Q_i$; every operation of $F_{\Theta}$ described below depends on the geometry only through these coordinates and their relative offsets, so the same parameters $\Theta$ apply to observations and queries from any geometry.
As illustrated in Fig.~\ref{fig:method_pipeline}, we realize $F_{\Theta}$ through an efficient, two-stage encoder--decoder pipeline:
\begin{enumerate}[label=\arabic*), leftmargin=1.5em, itemsep=0.1em, topsep=0.2em]
    \item \textbf{Continuous Ray Encoding (Sec.~\ref{subsec:method_fullcardconv}):} A cardinal-basis convolution aggregates features over local ray neighborhoods in GRS. The encoder is evaluated only once per object on $\mathcal O_i$ to yield observation features $H_i\in\mathbb R^{M_i\times 128}$.
    \item \textbf{Local Implicit Querying (Sec.~\ref{subsec:method_querying}):} For each target query $\mathbf z_q\in\mathcal Q_i$, a shared local implicit decoder extracts nearby encoded features and predicts residual corrections to an inverse-distance-weighted (IDW) baseline.
\end{enumerate}
This decoupled formulation allows the encoded features to be reused across an arbitrary number of target queries, achieving flexible cross-geometry prediction with high computational efficiency.

\subsection{Cardinal-Basis Convolution for Irregular Ray Encoding}
\label{subsec:method_fullcardconv}

To extract local features from irregularly distributed rays in GRS, the encoder performs continuous point convolution~\cite{wu2019pointconv} over local ray neighborhoods.
For an observed ray $a$, let $\mathcal N_{\mathrm e}(a)$ denote its $K_{\mathrm e}$ nearest observed rays in GRS and $\mathbf u_{aj}$ the relative offset of neighbor $j$ from ray $a$.
Instead of generating convolutional kernels via a coordinate MLP as in PointConv, we follow the basis-expanded filter parameterization of Xie et al.~\cite{xie2023fourier} and expand the continuous kernel over fixed 2D cardinal basis functions $\beta_{mn}(\mathbf u_{aj})$ constructed on a $3\times3$ grid of nodes ($m,n\in\{-1,0,1\}$) via cubic cardinal splines~\cite{keys1981cubic}.
The feature update at ray $a$ is then formulated as:
\begin{equation}
    \mathbf h'_a=\mathbf b+\sum_{j\in\mathcal N_{\mathrm e}(a)}\omega_{aj}\Big[\sum_{m,n=-1}^{1}\beta_{mn}(\mathbf u_{aj})\mathbf W_{mn}\Big]\mathbf h_j,
    \label{eq:fullcardconv}
\end{equation}
where $\mathbf h_j\in\mathbb R^{C_{\mathrm{in}}}$ is the input feature of neighbor $j$, $\mathbf W_{mn}\in\mathbb R^{C_{\mathrm{out}}\times C_{\mathrm{in}}}$ and $\mathbf b$ are learnable channel projection matrices and bias, and $\omega_{aj}$ is a learned density-compensation weight~\cite{wu2019pointconv}.

At the input stage, each observed ray combines its normalized measurement with a Fourier positional encoding $\gamma(\mathbf z_j)$~\cite{tancik2020fourier} of its embedded coordinate via a shallow MLP. 
Stacking residual blocks of such cardinal-basis convolution layers yields the observation feature matrix $H_i\in\mathbb R^{M_i\times128}$, which is computed once per object and forwarded to the local implicit decoder.

\subsection{Local Implicit Projection Querying}
\label{subsec:method_querying}

The encoded features $H_i$ reside on observed rays, whereas the desired projections are evaluated at arbitrary target rays $\mathcal Q_i$.
To bridge these locations, we develop a shared local implicit decoder inspired by coordinate-conditioned representations~\cite{chen2021liif}.
For a target ray $\mathbf z_q$, the decoder gathers the encoded features and normalized measurements $\bar y_j$ of its $K_{\mathrm d}$ nearest observed rays $\mathcal N_{\mathrm d}(q)$ in GRS.

Rather than predicting target values from scratch, we employ a measurement-anchored residual formulation.
The query prediction is formulated as an inverse-distance-weighted (IDW) combination of neighbor measurements augmented by learned residual corrections:
\begin{equation}
    \widehat{\bar p}_i(\mathbf z_q)=\sum_{j\in\mathcal N_{\mathrm d}(q)} w_{qj}\big[\bar y_j+\alpha\,g_{\Phi}(\mathbf c_{qj})\big],
    \label{eq:decoder}
\end{equation}
where $w_{qj}$ denotes the normalized inverse-distance weight~\cite{shepard1968idw} computed from the same ray distance that defines $\mathcal N_{\mathrm d}(q)$, $\alpha$ is a learnable scaling factor, and $g_{\Phi}$ is a lightweight MLP.
Here, the condition vector $\mathbf c_{qj}$ gathers the neighbor feature $\mathbf h_j$, measurement $\bar y_j$, relative spatial offset and distance to the query, query positional encoding $\gamma(\mathbf z_q)$, the statistics $(\mu_i,\sigma_i)$, and the local IDW estimate.
The final layer of $g_{\Phi}$ is initialized close to zero, so the prediction starts from the measurement-based IDW estimate.
Fig.~\ref{fig:method_pipeline}(b) illustrates this query architecture.

\subsection{Supervised Training and Task-Specific Inference}
\label{subsec:method_training}

\noindent\textbf{Training Objectives.}
The entire framework, including the continuous encoder, implicit decoder, and residual scaling, is trained end-to-end under supervised guidance.
Given normalized reference projections $\bar p_i$, the primary objective is the projection-domain $L_1$ loss over sampled target rays $\mathcal S_i$:
\begin{equation}
    \mathcal L_{\mathrm{proj}}
    =\frac{1}{|\mathcal B|}\sum_{i\in\mathcal B}
    \frac{1}{|\mathcal S_i|}\sum_{q\in\mathcal S_i}
    \left|\widehat{\bar p}_i(\mathbf z_q)-\bar p_i(\mathbf z_q)\right|,
    \label{eq:projection_loss}
\end{equation}
where $\mathcal B$ denotes a training batch.
For within-geometry completion, we separately weight the losses on observed and unobserved rays to balance reconstruction accuracy with measurement fidelity.
Furthermore, because \method{} is fully differentiable, it can be seamlessly plugged into downstream reconstruction networks and trained jointly using a combined loss $\mathcal L = \mathcal L_{\mathrm{proj}} + \lambda\mathcal L_{\mathrm{img}}$, where $\mathcal L_{\mathrm{img}}$ measures image-domain reconstruction error.

\noindent\textbf{Inference and Task Adaptation.}
At test time, the encoder extracts features once from the observed rays $\mathcal O_i$, and the decoder queries all desired rays in $\mathcal Q_i$ in a single forward pass.
For a fixed acquisition setting, the quantities that depend only on ray coordinates, namely the neighbor indices, the cardinal basis values, and the local densities, are computed once and reused for every slice.
Benefiting from the coordinate-based formulation, different downstream tasks are unified within this single prediction interface:
\begin{enumerate}[label=\alph*), leftmargin=1.5em, itemsep=0.1em, topsep=0.2em]
    \item \textbf{Within-geometry completion:} $\mathcal Q_i$ queries the unmeasured views on a denser grid of the same geometry.
    \item \textbf{Cross-geometry conversion:} $\mathcal Q_i$ specifies target ray coordinates from an entirely different scanner configuration.
    \item \textbf{Multi-geometry fusion:} Observations from multiple scans of the same object are directly aggregated into $\mathcal O_i$, after their values are brought to a common line-integral scale by fixed geometry-specific factors determined by the voxel spacing of each acquisition. The continuous convolution operates seamlessly over the joint irregular rays, fusing complementary measurements within local feature updates rather than post-processing separately restored sinograms.
\end{enumerate}
For observed rays that coincide with target queries, measurement consistency is preserved by directly maintaining their measured values.

\subsection{Ray Neighborhood Construction in GRS}
\label{subsec:method_neighborhoods}

While the coordinate embedding $\mathbf z$ in Eq.~\eqref{eq:grs_embedding} places rays in a continuous 2D Euclidean plane, constructing local neighborhoods for continuous convolution and querying requires balancing the radial and angular scales of discrete CT acquisitions.
We therefore measure the offset between two rays $a$ and $j$ directly in the $(\hat\theta,\rho)$ domain of GRS and normalize each component by its sampling interval:
\begin{equation}
    \mathbf u_{aj}=\left[\frac{2\sin(\Delta\hat\theta_{aj}/2)}{\sigma_\theta},\ \frac{\rho_j-\rho_a}{\sigma_\rho}\right]^{\mathsf T},
    \label{eq:ray_nu}
\end{equation}
where $\sigma_\theta$ and $\sigma_\rho$ are the characteristic angular and radial sampling intervals of the input acquisition (for an $N$-view fan-beam scan over $2\pi$, $\sigma_\theta=2\pi/N$), and $\Delta\hat\theta_{aj}\in(-\pi,\pi]$ is the difference $\hat\theta_j-\hat\theta_a$ wrapped to this interval, so that $2\sin(\Delta\hat\theta_{aj}/2)$ is the signed chord between the two directions on the unit circle.
A unit offset thus corresponds to roughly one sampling step in either direction, independent of the radius $\rho$.

The nearest-neighbor searches for $\mathcal N_{\mathrm e}(a)$ and $\mathcal N_{\mathrm d}(q)$ use the distance $\|\mathbf u\|$, and $\mathbf u_{aj}$ is also the argument of the cardinal basis functions in Eq.~\eqref{eq:fullcardconv}.
Table~\ref{tab:sgrs_reorg_ablation}(a) shows that this calibrated configuration is more effective than one built on uncalibrated GRS coordinates.

\FloatBarrier
\section{Experiments}
\label{sec:experiments}

We evaluate \method{} across three core projection tasks, alongside comprehensive efficiency benchmarks and ablation studies, assessing both projection-domain fidelity and downstream image reconstruction quality in all settings.
Specifically, our experiments investigate five key aspects:
\textbf{(1) Cross-geometry conversion (Sec.~\ref{subsec:exp_cross})} evaluates native projection mapping between heterogeneous acquisition geometries in a single forward pass, end-to-end joint optimization with downstream reconstruction networks, and generalization of trained models to unseen input view counts.
\textbf{(2) Within-geometry completion (Sec.~\ref{subsec:exp_within})} tests continuous ray interpolation on sparse-view acquisitions across various sparsities and target densities.
\textbf{(3) Multi-geometry fusion (Sec.~\ref{subsec:exp_fusion})} verifies the capability to fuse complementary measurements from multiple source acquisitions within a unified observation set, and shows that one checkpoint serves different input combinations and can be queried at a target geometry unseen in training.
\textbf{(4) Computational efficiency (Sec.~\ref{subsec:exp_efficiency})} benchmarks test-time inference speed against per-object GRS fitting, reducing per-image estimation \emph{from about ten minutes to a fraction of a second, up to a $10^{4}\times$ acceleration}.
\textbf{(5) Ablation analysis (Sec.~\ref{subsec:exp_ablation})} validates our architectural choices, including the cardinal-basis convolution operator and ray neighborhood formulations.

\definecolor{deltaGreen}{HTML}{187455}
\definecolor{deltaRed}{HTML}{B83F46}
\newcommand{\deltagood}[2]{\textsuperscript{\textcolor{deltaGreen}{\bfseries\ensuremath{\boldsymbol{#1}}\,#2}}}
\newcommand{\deltabad}[2]{\textsuperscript{\textcolor{deltaRed}{\bfseries\ensuremath{\boldsymbol{#1}}\,#2}}}

\begin{table}[tp]
\raggedright
\caption{Target-sinogram accuracy and downstream reconstruction for Fan90-to-Parallel180 conversion.}
\label{tab:sgrs_reorg_fan_cross_inr}
\label{tab:sgrs_reorg_fan_cross_grid}
\label{tab:sgrs_reorg_cross_downstream}
\vspace{-11pt}
\begingroup
\setlength{\tabcolsep}{2pt}
\renewcommand{\arraystretch}{1.0}
\fontsize{7}{8.2}\selectfont
\begin{center}
\begin{tabular*}{\columnwidth}{@{\extracolsep{\fill}}lccc@{}}
\toprule
\textbf{Method} & \textbf{Projection L1}$\downarrow$ & \textbf{Projection NRMSE}$\downarrow$ & \textbf{PSNR}$\uparrow$ \\
\midrule
\multicolumn{4}{l}{\textbf{(a) Comparisons with per-object fitting}} \\
CoIL & -- & -- & -- \\
CoIL w/ GRS & 14.11$\pm$2.19 & 5.10$\pm$1.43 & 34.81$\pm$1.37 \\
\textbf{\method{}} & 9.22$\pm$1.08 & 3.12$\pm$0.74 & 36.98$\pm$1.20 \\
\midrule
\multicolumn{4}{l}{\textbf{(b) Rebinning and regular-grid comparisons}} \\
Classical fan-to-parallel rebin & 21.71$\pm$3.21 & 11.47$\pm$2.13 & 29.14$\pm$0.84 \\
FCI-Net & 13.23$\pm$2.15 & 5.27$\pm$1.49 & 34.40$\pm$1.39 \\
SIN & 32.74$\pm$1.16 & 7.99$\pm$0.86 & 34.79$\pm$1.19 \\
DDPTransformer-SD & 44.78$\pm$1.03 & 11.62$\pm$1.59 & 35.86$\pm$1.25 \\
DuDoTrans-SRT & 10.18$\pm$1.47 & 3.76$\pm$0.98 & 36.11$\pm$1.27 \\
\textbf{\method{}} & 9.22$\pm$1.08 & 3.12$\pm$0.74 & 36.98$\pm$1.20 \\
\midrule
\multicolumn{4}{l}{\textbf{(c) Reconstruction with additional processing}} \\
GRS + FISTA-TV & 14.11$\pm$2.19 & 5.10$\pm$1.43 & 38.28$\pm$1.23 \\
GRS + FBP-UNet & 14.11$\pm$2.19 & 5.10$\pm$1.43 & 36.03$\pm$1.46 \\
GRS + LPD & 14.11$\pm$2.19 & 5.10$\pm$1.43 & 35.76$\pm$1.40 \\
\textbf{\method{} + FISTA-TV} & 9.22$\pm$1.08 & 3.12$\pm$0.74 & 38.84$\pm$0.93 \\
\textbf{\method{} + FBP-UNet} & 9.22$\pm$1.08 & 3.12$\pm$0.74 & 38.87$\pm$1.16 \\
\textbf{\method{} + LPD} & 9.22$\pm$1.08 & 3.12$\pm$0.74 & 38.78$\pm$1.15 \\
\textbf{\method{} + FBP-UNet (E2E)} & 8.29$\pm$1.24 & 2.92$\pm$0.73 & 40.00$\pm$1.00 \\
\bottomrule
\end{tabular*}
\end{center}
\endgroup\par
\vspace{1pt}
{\scriptsize ``--'': unavailable; CoIL has no GRS coordinates and cannot be queried at the rays of another geometry. Projection L1 and NRMSE are given in units of $10^{-3}$; PSNR (dB) is computed on the reconstructed images. In (c), the projection metrics of the separately trained rows refer to the unchanged predictions; only the downstream reconstruction differs. SD/SRT: sinogram-domain module only. E2E: end to end.}\par
\end{table}

\subsection{Experimental Settings}
\label{subsec:exp_settings}

\noindent\textbf{Datasets and Acquisition Geometries.}
Experiments are conducted on the 2016 NIH-AAPM-Mayo Clinic Low-Dose CT Grand Challenge dataset~\cite{mccollough2017ldct}, using 5,376 training slices, 560 test slices from patient case L067, and, following~\cite{linGRS}, 10 evaluation images shared across all tasks.
We simulate projection data under three distinct scanner geometries, denoted by acquisition type and view count: parallel-beam (Parallel$N$), fan-beam (Fan$N$), and static CT (Static$N$).

\noindent\textbf{Baselines and Downstream Reconstruction.}
We benchmark \method{} against three classes of methods:
(1)~\emph{Per-object fitting:} CoIL~\cite{sun2021coil}, its coordinate-mapped variant CoIL+, and their GRS counterparts CoIL w/ GRS and CoIL+ w/ GRS~\cite{linGRS};
(2)~\emph{Regular-grid supervised networks:} FCI-Net~\cite{guo2023interpolation}, SIN~\cite{zhao2018sin}, DDPTransformer-SD~\cite{li2022ddptransformer}, and DuDoTrans-SRT~\cite{wang2021dudotrans}, where the suffixes SD and SRT indicate that only the sinogram-domain module of each dual-domain network is used and its output is reconstructed by FBP;
(3)~\emph{Image-domain or analytical methods:} SCOPE~\cite{wu2023scope}, Spener~\cite{tian2025spener}, classical fan-to-parallel rebinning~\cite{kak1988principles}, and periodic linear interpolation.
To evaluate downstream reconstruction utility, predicted projections are reconstructed via FBP, FISTA-TV~\cite{beck2009fista}, FBP-UNet~\cite{jin2017deep,ronneberger2015unet}, and Learned Primal-Dual (LPD)~\cite{adler2018primaldual}.

\noindent\textbf{Evaluation Metrics.}
Prediction fidelity is evaluated in the projection domain via Projection L1, the mean absolute error, and Projection NRMSE, the relative $L_2$ error; in the multi-geometry experiments, Missing Projection L1 evaluates the same error only on target rays not supplied as observations.
Reconstruction quality is evaluated in the image domain via PSNR, NMSE, and FSIM~\cite{zhang2011fsim}.
Computational cost is quantified by test-time runtime.

\noindent\textbf{Implementation Details.}
The benchmark Fan90-to-Parallel180 model employs six residual blocks (128 channels), a $3\times3$ cardinal basis grid, $K_{\mathrm e}=12$ encoding neighbors, and $K_{\mathrm d}=6$ query neighbors ($\approx$1.14M parameters).
It is trained for 50 epochs using AdamW (learning rate $2\times10^{-4}$) with 4,096 sampled query rays per iteration.
Task-specific configurations, downstream fine-tuning schedules, and additional visual comparisons are provided in the supplementary material.

\begin{figure*}[t]
\setlength{\abovecaptionskip}{1pt}
\centering
\includegraphics[width=\textwidth]{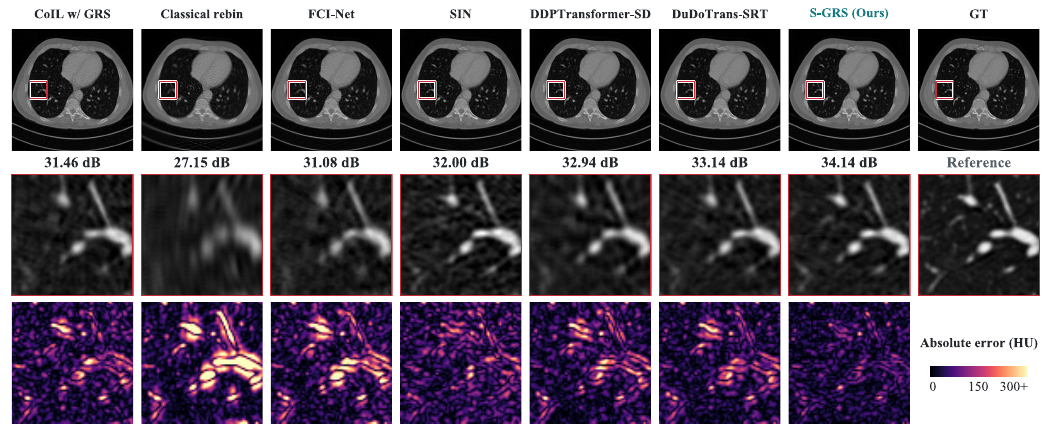}
\caption{Qualitative comparison for Fan90-to-Parallel180 conversion.}
\label{fig:table1_visualization}
\end{figure*}

\begin{figure*}[t]
\setlength{\abovecaptionskip}{1pt}
\centering
\includegraphics[width=\textwidth]{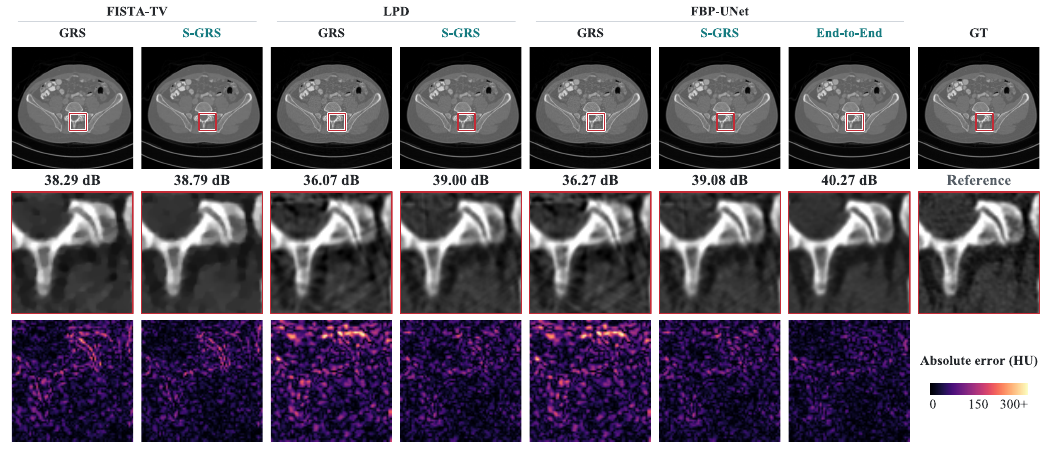}
\caption{Qualitative comparison of FISTA-TV, LPD, and FBP-UNet reconstruction from projections predicted by per-object GRS fitting and \method{}.
End-to-End denotes joint training of \method{} with FBP-UNet through differentiable FBP.}
\label{fig:table1_postprocess_visualization}
\end{figure*}

\subsection{Cross-Geometry Projection Conversion}
\label{subsec:exp_cross}
Cross-geometry conversion predicts the complete sinogram of a target geometry from observations acquired in a different geometry.
The target rays generally coincide with no observed ray, so every target value must be inferred from rays sampled along another trajectory.
We evaluate Fan90-to-Parallel180 conversion against both per-object fitting and rebinning-based regular-grid networks, conversion of Static45 observations to three target geometries, and the transfer of the Fan90 models to unseen input view counts.

\begin{figure*}[t]
\setlength{\abovecaptionskip}{1pt}
\centering
\includegraphics[width=\textwidth]{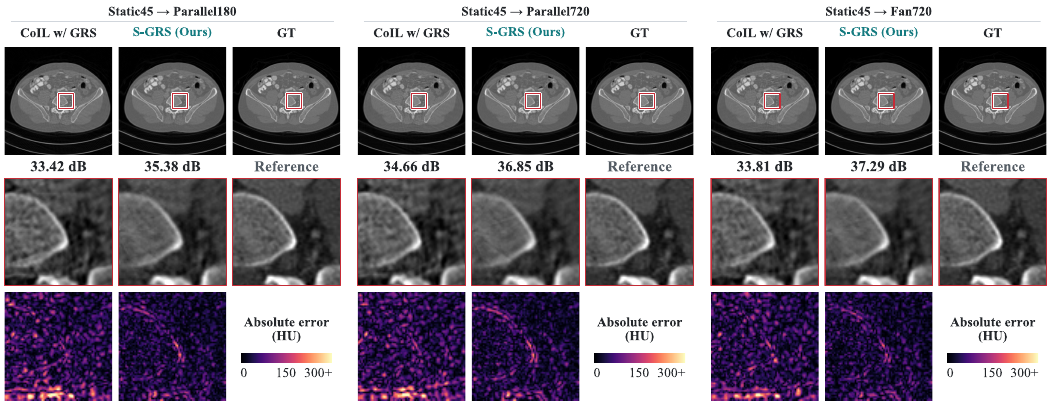}
\caption{Qualitative comparison of Static45 conversion to Parallel180, Parallel720, and Fan720 targets.}
\label{fig:table2_visualization}
\end{figure*}

\begin{table*}[tp]
\raggedright
\caption{Cross-geometry conversion from Static45 observations and reconstruction under each target geometry.}
\label{tab:sgrs_reorg_static_cross}
\begingroup
\setlength{\tabcolsep}{3pt}
\renewcommand{\arraystretch}{1.0}
\fontsize{7}{8.2}\selectfont
\begin{tabular*}{\textwidth}{@{\extracolsep{\fill}}lccccccccc@{}}
\toprule
& \multicolumn{3}{c}{Static45$\rightarrow$Parallel180} & \multicolumn{3}{c}{Static45$\rightarrow$Parallel720} & \multicolumn{3}{c}{Static45$\rightarrow$Fan720} \\
\cmidrule(lr){2-4}\cmidrule(lr){5-7}\cmidrule(lr){8-10}
\textbf{Method} & \textbf{PSNR}$\uparrow$ & \textbf{NMSE}$\downarrow$ & \textbf{FSIM}$\uparrow$ & \textbf{PSNR}$\uparrow$ & \textbf{NMSE}$\downarrow$ & \textbf{FSIM}$\uparrow$ & \textbf{PSNR}$\uparrow$ & \textbf{NMSE}$\downarrow$ & \textbf{FSIM}$\uparrow$ \\
\midrule
\multicolumn{10}{l}{\textbf{(a) Comparisons with per-object fitting}} \\
CoIL & -- & -- & -- & -- & -- & -- & -- & -- & -- \\
CoIL+ & 25.64$\pm$0.93 & 0.170$\pm$0.027 & 0.882$\pm$0.017 & 25.71$\pm$0.90 & 0.169$\pm$0.026 & 0.888$\pm$0.014 & 25.69$\pm$0.91 & 0.169$\pm$0.026 & 0.887$\pm$0.015 \\
CoIL w/ GRS & 33.62$\pm$1.32 & 0.068$\pm$0.015 & 0.954$\pm$0.013 & 34.54$\pm$1.56 & 0.062$\pm$0.014 & 0.960$\pm$0.010 & 33.88$\pm$1.20 & 0.066$\pm$0.013 & 0.955$\pm$0.011 \\
\textbf{\method{}} & 35.67$\pm$1.26 & 0.054$\pm$0.011 & 0.969$\pm$0.008 & 36.87$\pm$1.27 & 0.047$\pm$0.010 & 0.973$\pm$0.006 & 37.31$\pm$1.33 & 0.045$\pm$0.010 & 0.975$\pm$0.006 \\
\midrule
\multicolumn{10}{l}{\textbf{(b) Reconstruction with additional processing}} \\
GRS + FISTA-TV & 36.56$\pm$1.21 & 0.049$\pm$0.010 & 0.966$\pm$0.005 & 35.94$\pm$1.53 & 0.052$\pm$0.011 & 0.967$\pm$0.007 & 36.01$\pm$1.17 & 0.052$\pm$0.010 & 0.965$\pm$0.006 \\
GRS + FBP-UNet & 34.51$\pm$1.37 & 0.062$\pm$0.014 & 0.958$\pm$0.011 & 34.07$\pm$1.50 & 0.065$\pm$0.014 & 0.958$\pm$0.011 & 33.95$\pm$1.22 & 0.066$\pm$0.013 & 0.954$\pm$0.011 \\
GRS + LPD & 34.12$\pm$1.34 & 0.065$\pm$0.014 & 0.958$\pm$0.011 & 33.89$\pm$1.49 & 0.066$\pm$0.014 & 0.958$\pm$0.011 & 33.86$\pm$1.20 & 0.066$\pm$0.013 & 0.954$\pm$0.011 \\
\textbf{\method{} + FISTA-TV} & 37.37$\pm$1.05 & 0.044$\pm$0.008 & 0.968$\pm$0.004 & 37.66$\pm$1.18 & 0.043$\pm$0.008 & 0.972$\pm$0.005 & 37.74$\pm$1.09 & 0.042$\pm$0.007 & 0.970$\pm$0.004 \\
\textbf{\method{} + FBP-UNet} & 37.19$\pm$1.32 & 0.045$\pm$0.010 & 0.974$\pm$0.006 & 37.06$\pm$1.31 & 0.046$\pm$0.010 & 0.973$\pm$0.006 & 37.76$\pm$1.38 & 0.043$\pm$0.009 & 0.975$\pm$0.006 \\
\textbf{\method{} + LPD} & 36.98$\pm$1.28 & 0.046$\pm$0.010 & 0.973$\pm$0.006 & 36.85$\pm$1.30 & 0.047$\pm$0.010 & 0.973$\pm$0.006 & 37.70$\pm$1.37 & 0.043$\pm$0.009 & 0.975$\pm$0.006 \\
\textbf{\method{} + FBP-UNet (E2E)} & 39.08$\pm$1.10 & 0.036$\pm$0.006 & 0.978$\pm$0.004 & 39.37$\pm$1.09 & 0.035$\pm$0.006 & 0.979$\pm$0.004 & 39.57$\pm$1.04 & 0.034$\pm$0.006 & 0.980$\pm$0.004 \\
\bottomrule
\end{tabular*}
\endgroup\par
\vspace{3pt}
{\scriptsize Mean $\pm$ population standard deviation over 10 images; ``--'': unavailable; CoIL has no GRS coordinates and cannot be queried at the rays of another geometry. PSNR (dB), NMSE, and FSIM are computed on the reconstructed images under each target geometry. E2E: end to end.}\par
\end{table*}

\subsubsection{Fan-beam to parallel-beam conversion}
Table~\ref{tab:sgrs_reorg_fan_cross_inr} evaluates Fan90-to-Parallel180 prediction against per-object fitting methods, rebinning-based regular-grid baselines, and downstream reconstruction combinations.
Projection metrics are computed on the denormalized target sinogram ($180\times736$ rays), and PSNR on the corresponding reconstructed images.

\noindent\textbf{Base Conversion Performance.}
In Table~\ref{tab:sgrs_reorg_fan_cross_inr}(a)--(b), \method{} achieves the lowest Projection L1 and NRMSE and the highest FBP reconstruction PSNR (36.98\,dB).
CoIL w/ GRS fits a separate network to each test object without a prediction rule shared across training cases, and the regular-grid baselines operate on an analytically rebinned sinogram and inherit its interpolation error, whereas \method{} predicts the target rays directly from the Fan90 observations.
DDPTransformer-SD reaches a comparatively high PSNR despite the largest Projection L1 in the table, because its sinogram-domain module is trained only through an image-domain loss and receives no direct supervision toward the target projection values.
Fig.~\ref{fig:table1_visualization} shows that classical rebinning blurs the fine branching structure in the zoomed region and the regular-grid baselines leave speckled residual error along its boundary, whereas the reconstruction and error map of \method{} are closest to the reference.

\noindent\textbf{Downstream Reconstruction and Joint Training.}
With downstream reconstruction (Table~\ref{tab:sgrs_reorg_fan_cross_inr}(c)), \method{} outperforms per-object GRS fitting under all three algorithms (e.g., 38.78\,dB vs.\ 35.76\,dB with LPD), and Fig.~\ref{fig:table1_postprocess_visualization} shows sharper bone structure and lower reconstruction error.
Because \method{} is feed-forward and differentiable, it can also be fine-tuned end to end (E2E) with FBP-UNet through a differentiable FBP operator, jointly optimizing projection prediction and reconstruction.
E2E training gives the best result in the table, raising PSNR to 40.00\,dB, 1.13\,dB above the separately trained \method{} + FBP-UNet and 3.97\,dB above GRS + FBP-UNet, while also lowering Projection L1 and NRMSE.

\subsubsection{Static CT conversion to different target geometries}
Static45 places its sources on two linear arrays rather than a circular trajectory, producing a far more irregular and nonuniform ray sampling than circular fan-beam CT.
Regular-grid supervised networks are tied to circular view--detector grids and cannot be applied here without nontrivial rebinning, so this comparison covers per-object fitting methods and downstream reconstruction.
Table~\ref{tab:sgrs_reorg_static_cross} converts the same Static45 observations to three targets, Parallel180, Parallel720, and Fan720, covering both cross-geometry mapping and dense target sampling.

\noindent\textbf{Cross-Geometry and Multi-Density Performance.}
In Table~\ref{tab:sgrs_reorg_static_cross}(a), CoIL+, which applies a direct coordinate mapping without the GRS representation, reaches only about 25.7\,dB on this non-circular acquisition, and CoIL w/ GRS raises it to 33.6--34.5\,dB through per-object fitting.
\method{} improves on CoIL w/ GRS by more than 2\,dB for all three targets (e.g., 37.31\,dB vs.\ 33.88\,dB for Static45$\rightarrow$Fan720), with lower NMSE and higher FSIM.
Its PSNR also rises from Parallel180 to the 720-view targets, consistent with the reduced angular aliasing of FBP on a denser predicted sinogram.
In Fig.~\ref{fig:table2_visualization}, CoIL w/ GRS leaves grainy residual error across the zoomed region and a strong error band at the lower bone edge for all three targets, whereas the error maps of \method{} are markedly darker.

\noindent\textbf{Downstream and End-to-End Joint Optimization.}
The advantage holds under FISTA-TV, FBP-UNet, and LPD for all three targets (Table~\ref{tab:sgrs_reorg_static_cross}(b)).
E2E training with FBP-UNet adds 1.8--2.3\,dB over the separately trained \method{} + FBP-UNet, reaching 39.57\,dB for Static45$\rightarrow$Fan720, and exceeds GRS + FBP-UNet by 4.6--5.6\,dB.

\subsubsection{Generalization to unseen input view counts}
\label{subsubsec:exp_view_generalization}
For a regular-grid network, a change in the input view count alters the angular spacing of the measured rays and, after rebinning, the interpolation-error pattern that the network was trained to correct on Fan90 data.
We test this by applying the Fan90-to-Parallel180 models of Table~\ref{tab:sgrs_reorg_fan_cross_inr}, without retraining, to Fan75, Fan60, and Fan30 inputs (Table~\ref{tab:sgrs_reorg_view_generalization}).
Fan75 and Fan60 are simulated with the same scanner parameters as Fan90, and Fan30 keeps every third view of Fan90.
The regular-grid networks receive the rebinned Parallel180 sinogram of each input, whereas \method{} takes the observed rays directly, with $\sigma_\theta$ in Eq.~\eqref{eq:ray_nu} set to the view interval $2\pi/N$ of the $N$-view input and all network parameters unchanged.

\method{} achieves the lowest projection errors and the highest PSNR for all three unseen inputs.
With Fan75 input, the regular-grid networks lose 3.5--4.9\,dB relative to their Fan90 results, more than the 0.9\,dB lost by the rebinned sinogram they operate on, whereas \method{} loses 1.6\,dB and leads the best baseline, DuDoTrans-SRT, by 4.0\,dB; the margin remains 4.4\,dB with Fan60 input.
With Fan30 input, only one third of the training views remain and all methods degrade markedly; the regular-grid networks improve on the rebinned sinogram by only 0.1--0.2\,dB, whereas \method{} still leads the best baseline by 1.9\,dB.
Because \method{} identifies each measurement by its ray coordinates, a change in view count only changes which rays are observed, not what each input represents.

\begin{table*}[tp]
\raggedright
\caption{Fan90-to-Parallel180 models applied to unseen input view counts without retraining.}
\label{tab:sgrs_reorg_view_generalization}
\begingroup
\setlength{\tabcolsep}{3pt}
\renewcommand{\arraystretch}{1.0}
\fontsize{7}{8.2}\selectfont
\begin{tabular*}{\textwidth}{@{\extracolsep{\fill}}lccccccccc@{}}
\toprule
& \multicolumn{3}{c}{Fan75$\rightarrow$Parallel180} & \multicolumn{3}{c}{Fan60$\rightarrow$Parallel180} & \multicolumn{3}{c}{Fan30$\rightarrow$Parallel180} \\
\cmidrule(lr){2-4}\cmidrule(lr){5-7}\cmidrule(lr){8-10}
\textbf{Method} & \textbf{L1}$\downarrow$ & \textbf{NRMSE}$\downarrow$ & \textbf{PSNR}$\uparrow$ & \textbf{L1}$\downarrow$ & \textbf{NRMSE}$\downarrow$ & \textbf{PSNR}$\uparrow$ & \textbf{L1}$\downarrow$ & \textbf{NRMSE}$\downarrow$ & \textbf{PSNR}$\uparrow$ \\
\midrule
Classical fan-to-parallel rebin & 26.23$\pm$3.82 & 13.39$\pm$2.48 & 28.21$\pm$0.84 & 32.45$\pm$4.74 & 16.27$\pm$3.00 & 27.09$\pm$0.83 & 61.16$\pm$9.18 & 26.28$\pm$5.27 & 24.47$\pm$0.85 \\
FCI-Net & 20.21$\pm$2.90 & 9.38$\pm$1.92 & 30.91$\pm$1.02 & 28.59$\pm$4.14 & 14.32$\pm$2.70 & 28.24$\pm$0.88 & 59.74$\pm$8.95 & 25.89$\pm$5.18 & 24.65$\pm$0.85 \\
SIN & 45.13$\pm$3.31 & 12.64$\pm$2.43 & 29.88$\pm$1.19 & 50.18$\pm$3.83 & 15.99$\pm$2.89 & 27.83$\pm$0.94 & 74.58$\pm$7.73 & 26.33$\pm$5.05 & 24.71$\pm$0.86 \\
DDPTransformer-SD & 49.85$\pm$2.21 & 13.60$\pm$2.22 & 30.97$\pm$1.15 & 56.48$\pm$3.15 & 16.78$\pm$2.83 & 28.52$\pm$0.97 & 83.49$\pm$7.73 & 28.06$\pm$5.26 & 24.57$\pm$0.86 \\
DuDoTrans-SRT & 21.89$\pm$3.43 & 9.43$\pm$2.16 & 31.44$\pm$1.12 & 26.57$\pm$3.89 & 12.69$\pm$2.49 & 29.15$\pm$0.93 & 59.43$\pm$9.07 & 25.90$\pm$5.27 & 24.64$\pm$0.87 \\
\textbf{\method{}} & 12.06$\pm$1.51 & 4.29$\pm$1.05 & 35.43$\pm$1.23 & 14.92$\pm$2.06 & 6.10$\pm$1.49 & 33.51$\pm$1.20 & 42.83$\pm$4.98 & 17.59$\pm$3.53 & 26.63$\pm$1.01 \\
\bottomrule
\end{tabular*}
\endgroup\par
\vspace{3pt}
{\scriptsize All models are the Fan90-trained checkpoints of Table~\ref{tab:sgrs_reorg_fan_cross_inr}, used without retraining; their Fan90 results are given there. The regular-grid networks receive the rebinned Parallel180 sinogram of each input. Projection L1 and NRMSE are computed over all $180\times736$ target rays and given in units of $10^{-3}$; PSNR (dB) is computed on FBP reconstructions. Mean $\pm$ population standard deviation over 10 images.}\par
\end{table*}

\begin{table*}[tp]
\raggedright
\caption{Within-geometry projection completion: regular-grid comparisons under fan-beam and parallel-beam acquisitions.}
\label{tab:sgrs_reorg_fan_grid}
\label{tab:sgrs_reorg_parallel_grid}
\begingroup
\setlength{\tabcolsep}{1.7pt}
\renewcommand{\arraystretch}{1.0}
\fontsize{7}{8.2}\selectfont
\begin{tabular*}{\textwidth}{@{\extracolsep{\fill}}lrcccccccc}
\toprule
& & \multicolumn{4}{c}{Fan-beam completion} & \multicolumn{4}{c}{Parallel-beam completion} \\
\cmidrule(lr){3-6}\cmidrule(lr){7-10}
\textbf{Method} & \textbf{Params.} & \shortstack{\textbf{Proj.}\\\textbf{L1}$\downarrow$} & \textbf{PSNR}$\uparrow$ & \textbf{NMSE}$\downarrow$ & \textbf{FSIM}$\uparrow$ & \shortstack{\textbf{Proj.}\\\textbf{L1}$\downarrow$} & \textbf{PSNR}$\uparrow$ & \textbf{NMSE}$\downarrow$ & \textbf{FSIM}$\uparrow$ \\
\midrule
\multicolumn{10}{l}{\textit{$\times 2$ (90$\rightarrow$180 views)}} \\
Periodic linear interpolation & 0 & 0.0107$\pm$0.0016 & 28.14$\pm$0.95 & 0.128$\pm$0.020 & 0.865$\pm$0.021 & 0.0079$\pm$0.0011 & 33.78$\pm$0.95 & 0.067$\pm$0.010 & 0.958$\pm$0.008 \\
FCI-Net & 52.13K & 0.0063$\pm$0.0011 & 30.89$\pm$1.17 & 0.093$\pm$0.017 & 0.893$\pm$0.020 & 0.0049$\pm$0.0008 & 37.35$\pm$1.24 & 0.044$\pm$0.009 & 0.978$\pm$0.007 \\
SIN & 17.26M & 0.0083$\pm$0.0007 & 30.52$\pm$1.11 & 0.097$\pm$0.017 & 0.886$\pm$0.020 & 0.0196$\pm$0.0013 & 36.67$\pm$1.14 & 0.048$\pm$0.008 & 0.974$\pm$0.008 \\
DDPTransformer-SD & 187.30K & 0.0484$\pm$0.0028 & 32.41$\pm$1.07 & 0.078$\pm$0.014 & 0.924$\pm$0.012 & 0.0279$\pm$0.0009 & 38.53$\pm$1.26 & 0.039$\pm$0.007 & 0.981$\pm$0.005 \\
DuDoTrans-SRT & 220.95K & 0.0071$\pm$0.0011 & 31.06$\pm$1.13 & 0.091$\pm$0.016 & 0.895$\pm$0.019 & 0.0046$\pm$0.0008 & 37.68$\pm$1.21 & 0.043$\pm$0.008 & 0.979$\pm$0.006 \\
\textbf{\method{}} & 1.14M & 0.0029$\pm$0.0004 & 31.10$\pm$1.13 & 0.091$\pm$0.016 & 0.894$\pm$0.020 & 0.0039$\pm$0.0006 & 37.83$\pm$1.16 & 0.042$\pm$0.007 & 0.980$\pm$0.006 \\
\midrule
\multicolumn{10}{l}{\textit{$\times 4$ (45$\rightarrow$180 views)}} \\
Periodic linear interpolation & 0 & 0.0265$\pm$0.0038 & 25.03$\pm$0.85 & 0.182$\pm$0.026 & 0.832$\pm$0.024 & 0.0215$\pm$0.0033 & 28.55$\pm$0.88 & 0.122$\pm$0.018 & 0.897$\pm$0.013 \\
FCI-Net & 54.34K & 0.0175$\pm$0.0027 & 28.40$\pm$1.10 & 0.124$\pm$0.022 & 0.876$\pm$0.020 & 0.0136$\pm$0.0024 & 33.77$\pm$1.43 & 0.067$\pm$0.015 & 0.953$\pm$0.012 \\
SIN & 17.26M & 0.0228$\pm$0.0018 & 29.52$\pm$1.13 & 0.109$\pm$0.019 & 0.873$\pm$0.019 & 0.0166$\pm$0.0016 & 34.80$\pm$1.31 & 0.060$\pm$0.012 & 0.957$\pm$0.010 \\
DDPTransformer-SD & 187.30K & 0.0787$\pm$0.0029 & 30.99$\pm$1.18 & 0.092$\pm$0.018 & 0.910$\pm$0.013 & 0.0315$\pm$0.0015 & 35.94$\pm$1.44 & 0.053$\pm$0.012 & 0.967$\pm$0.008 \\
DuDoTrans-SRT & 220.95K & 0.0156$\pm$0.0025 & 29.92$\pm$1.20 & 0.104$\pm$0.020 & 0.886$\pm$0.018 & 0.0124$\pm$0.0022 & 35.07$\pm$1.43 & 0.058$\pm$0.013 & 0.962$\pm$0.010 \\
\textbf{\method{}} & 1.14M & 0.0079$\pm$0.0013 & 30.47$\pm$1.17 & 0.098$\pm$0.018 & 0.887$\pm$0.020 & 0.0103$\pm$0.0019 & 35.61$\pm$1.42 & 0.055$\pm$0.012 & 0.966$\pm$0.009 \\
\midrule
\multicolumn{10}{l}{\textit{$\times 6$ (30$\rightarrow$180 views)}} \\
Periodic linear interpolation & 0 & 0.0396$\pm$0.0058 & 23.98$\pm$0.88 & 0.206$\pm$0.030 & 0.819$\pm$0.023 & 0.0337$\pm$0.0050 & 26.28$\pm$0.83 & 0.158$\pm$0.022 & 0.867$\pm$0.016 \\
FCI-Net & 54.34K & 0.0291$\pm$0.0041 & 26.09$\pm$0.92 & 0.161$\pm$0.024 & 0.862$\pm$0.019 & 0.0222$\pm$0.0037 & 30.82$\pm$1.27 & 0.094$\pm$0.019 & 0.927$\pm$0.014 \\
SIN & 17.26M & 0.0284$\pm$0.0028 & 28.04$\pm$1.06 & 0.129$\pm$0.022 & 0.862$\pm$0.019 & 0.0307$\pm$0.0021 & 31.66$\pm$1.09 & 0.085$\pm$0.015 & 0.941$\pm$0.012 \\
DDPTransformer-SD & 187.30K & 0.0692$\pm$0.0038 & 28.97$\pm$1.11 & 0.116$\pm$0.021 & 0.896$\pm$0.013 & 0.0444$\pm$0.0030 & 33.55$\pm$1.43 & 0.069$\pm$0.016 & 0.951$\pm$0.009 \\
DuDoTrans-SRT & 220.95K & 0.0246$\pm$0.0039 & 28.60$\pm$1.20 & 0.122$\pm$0.023 & 0.883$\pm$0.017 & 0.0201$\pm$0.0034 & 32.73$\pm$1.38 & 0.076$\pm$0.017 & 0.944$\pm$0.011 \\
\textbf{\method{}} & 1.14M & 0.0131$\pm$0.0021 & 29.37$\pm$1.17 & 0.111$\pm$0.021 & 0.878$\pm$0.020 & 0.0171$\pm$0.0029 & 33.41$\pm$1.41 & 0.070$\pm$0.016 & 0.951$\pm$0.009 \\
\bottomrule
\end{tabular*}
\endgroup\par
\vspace{1pt}
{\scriptsize Model type by method: Periodic linear interpolation, non-learning; FCI-Net, local CNN; SIN, GAN-based CNN; DDPTransformer-SD and DuDoTrans-SRT, sinogram-domain Transformer module only (image-domain module excluded); \method{}, GRS convolution.}\par
\end{table*}

\begin{table}[tp]
\raggedright
\caption{Within-geometry comparisons with per-object fitting for fan-beam and static CT acquisitions.}
\label{tab:sgrs_reorg_fan_inr}
\label{tab:sgrs_reorg_static_completion}
\label{tab:sgrs_reorg_fan_downstream}
\vspace{-11pt}
\begingroup
\setlength{\tabcolsep}{4pt}
\renewcommand{\arraystretch}{1.0}
\fontsize{7}{8.2}\selectfont
\begin{center}
\begin{tabular*}{\columnwidth}{@{\extracolsep{\fill}}lccc@{}}
\toprule
\textbf{Method} & \textbf{PSNR}$\uparrow$ & \textbf{NMSE}$\downarrow$ & \textbf{FSIM}$\uparrow$ \\
\midrule
\multicolumn{4}{l}{\textbf{(a) Fan90$\rightarrow$Fan180}} \\
\multicolumn{4}{l}{\textit{(a.1) Base comparisons}} \\
CoIL & 29.80$\pm$1.23 & 0.106$\pm$0.021 & 0.878$\pm$0.023 \\
CoIL+ & 28.80$\pm$1.29 & 0.119$\pm$0.022 & 0.862$\pm$0.024 \\
CoIL w/ GRS & 30.50$\pm$1.18 & 0.098$\pm$0.018 & 0.882$\pm$0.022 \\
\textbf{\method{}} & 31.10$\pm$1.13 & 0.091$\pm$0.016 & 0.894$\pm$0.020 \\
\addlinespace[2pt]
\multicolumn{4}{l}{\textit{(a.2) Reconstruction with additional processing}} \\
GRS + FISTA-TV & 37.83$\pm$1.18 & 0.042$\pm$0.008 & 0.975$\pm$0.005 \\
GRS + FBP-UNet & 37.84$\pm$1.39 & 0.042$\pm$0.009 & 0.975$\pm$0.006 \\
GRS + LPD & 37.23$\pm$1.48 & 0.045$\pm$0.011 & 0.971$\pm$0.009 \\
\textbf{\method{} + FISTA-TV} & 38.40$\pm$0.91 & 0.039$\pm$0.005 & 0.977$\pm$0.003 \\
\textbf{\method{} + FBP-UNet} & 39.55$\pm$1.11 & 0.034$\pm$0.006 & 0.981$\pm$0.004 \\
\textbf{\method{} + LPD} & 39.82$\pm$1.12 & 0.033$\pm$0.006 & 0.983$\pm$0.003 \\
\textbf{\method{} + FBP-UNet (E2E)} & 39.85$\pm$1.06 & 0.033$\pm$0.005 & 0.980$\pm$0.003 \\
\midrule
\multicolumn{4}{l}{\textbf{(b) Static45$\rightarrow$Static450}} \\
CoIL & 30.63$\pm$1.29 & 0.096$\pm$0.019 & 0.919$\pm$0.015 \\
CoIL+ & 25.45$\pm$0.88 & 0.174$\pm$0.026 & 0.876$\pm$0.015 \\
CoIL w/ GRS & 34.57$\pm$1.30 & 0.061$\pm$0.013 & 0.961$\pm$0.010 \\
\textbf{\method{}} & 37.58$\pm$1.31 & 0.043$\pm$0.009 & 0.977$\pm$0.006 \\
\bottomrule
\end{tabular*}
\end{center}
\endgroup\par
\vspace{1pt}
{\scriptsize E2E: end to end.}\par
\end{table}

\begin{figure}[tp]
\setlength{\abovecaptionskip}{1pt}
\centering
\includegraphics[width=\columnwidth]{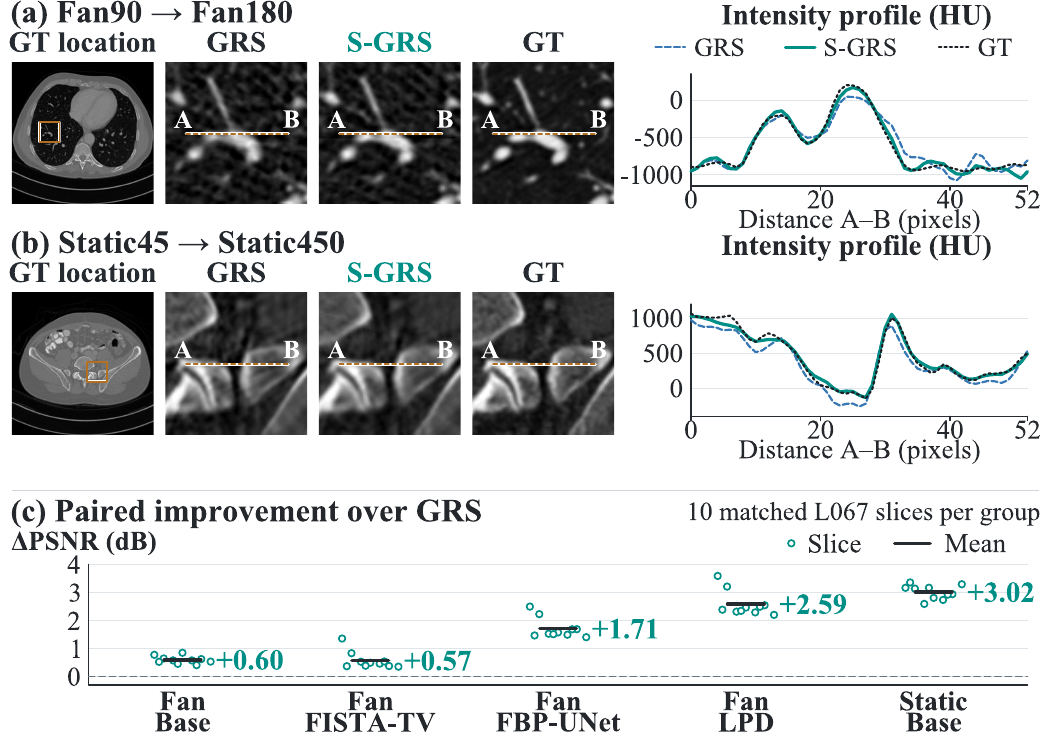}
\caption{Structural detail and paired reconstruction gains for Fan90-to-Fan180 and Static45-to-Static450 completion (case L067). (a)-(b) Zoomed reconstructions and intensity profiles along line A--B. (c) Paired PSNR gain of \method{} over GRS across the 10 evaluated slices, with group means.}
\label{fig:table4_visualization}
\end{figure}

\subsection{Within-Geometry Projection Completion}
\label{subsec:exp_within}
Unlike cross-geometry conversion, within-geometry completion predicts rays interleaved between the observed views of the same trajectory, so its difficulty is set by the completion factor rather than by a change of geometry.

\subsubsection{Comparison with regular-grid supervised methods}
\label{subsubsec:exp_grid}
Table~\ref{tab:sgrs_reorg_fan_grid} evaluates fan-beam and parallel-beam completion from 90, 45, and 30 input views to 180 target views against non-learning interpolation, a local CNN (FCI-Net~\cite{guo2023interpolation}), an adversarial network (SIN~\cite{zhao2018sin}), and Transformers (DDPTransformer-SD~\cite{li2022ddptransformer} and DuDoTrans-SRT~\cite{wang2021dudotrans}).
This setting tests ray prediction within the same acquisition family at completion factors of $\times 2$, $\times 4$, and $\times 6$.

\noindent\textbf{Projection Fidelity and Reconstruction Accuracy.}
\method{} achieves the lowest Projection L1 among all methods in all six configurations.
For Fan90-to-Fan180, it reduces Projection L1 to 0.0029, more than 50\% below FCI-Net (0.0063) and DuDoTrans-SRT (0.0071).
At $\times 6$ with 30 input views, it reaches 0.0131 Projection L1 and 29.37\,dB PSNR on fan-beam CT, 3.28\,dB above FCI-Net and 0.77\,dB above DuDoTrans-SRT, and parallel-beam completion shows the same ordering.
DDPTransformer-SD is trained only through an image-domain loss, so its sinogram output is never fitted to the target projection values: it reaches high image PSNR, but its Projection L1 exceeds even that of linear interpolation in every configuration (e.g., 0.0484 vs.\ 0.0107 for Fan90-to-Fan180).
Excluding it, \method{} also gives the highest PSNR in all six configurations.
A qualitative visualization for this comparison is provided in the supplementary material.

\begin{table*}[tp]
\raggedright
\caption{Within-geometry parallel-beam comparisons across input sparsities, output query densities, and reconstruction methods.}
\label{tab:sgrs_reorg_parallel_inr}
\label{tab:sgrs_reorg_parallel_downstream}
\begingroup
\setlength{\tabcolsep}{3pt}
\renewcommand{\arraystretch}{1.0}
\fontsize{7}{8.2}\selectfont
\begin{tabular*}{\textwidth}{@{\extracolsep{\fill}}lccccccccc}
\toprule
& \multicolumn{3}{c}{\shortstack{Input: 30 views\\($\rightarrow$60/90/180)}} & \multicolumn{3}{c}{\shortstack{Input: 60 views\\($\rightarrow$120/180/360)}} & \multicolumn{3}{c}{\shortstack{Input: 90 views\\($\rightarrow$180/270/540)}} \\
\cmidrule(lr){2-4}\cmidrule(lr){5-7}\cmidrule(lr){8-10}
\textbf{Method} & \textbf{PSNR}$\uparrow$ & \textbf{NMSE}$\downarrow$ & \textbf{FSIM}$\uparrow$ & \textbf{PSNR}$\uparrow$ & \textbf{NMSE}$\downarrow$ & \textbf{FSIM}$\uparrow$ & \textbf{PSNR}$\uparrow$ & \textbf{NMSE}$\downarrow$ & \textbf{FSIM}$\uparrow$ \\
\midrule
\multicolumn{10}{l}{\textit{Base comparisons across output densities}} \\
SCOPE & 29.84$\pm$0.80 & 0.104$\pm$0.013 & 0.912$\pm$0.006 & 34.24$\pm$0.86 & 0.063$\pm$0.008 & 0.957$\pm$0.004 & 35.89$\pm$0.78 & 0.052$\pm$0.006 & 0.973$\pm$0.003 \\
Spener & 29.60$\pm$1.06 & 0.108$\pm$0.018 & 0.909$\pm$0.012 & 34.47$\pm$1.15 & 0.062$\pm$0.011 & 0.956$\pm$0.008 & 36.58$\pm$0.88 & 0.048$\pm$0.006 & 0.974$\pm$0.004 \\
CoIL+ w/ GRS ($\times 2$) & 25.20$\pm$1.02 & 0.179$\pm$0.031 & 0.771$\pm$0.030 & 32.31$\pm$1.29 & 0.080$\pm$0.017 & 0.919$\pm$0.020 & 36.50$\pm$1.24 & 0.049$\pm$0.010 & 0.973$\pm$0.008 \\
CoIL+ w/ GRS ($\times 3$) & 27.75$\pm$1.22 & 0.134$\pm$0.026 & 0.843$\pm$0.028 & 34.75$\pm$1.45 & 0.060$\pm$0.014 & 0.959$\pm$0.013 & 37.69$\pm$1.27 & 0.043$\pm$0.009 & 0.978$\pm$0.006 \\
CoIL+ w/ GRS ($\times 6$) & 29.93$\pm$1.43 & 0.105$\pm$0.023 & 0.913$\pm$0.019 & 35.53$\pm$1.51 & 0.055$\pm$0.013 & 0.964$\pm$0.010 & 37.86$\pm$1.30 & 0.042$\pm$0.009 & 0.978$\pm$0.006 \\
\textbf{\method{}} ($\times 2$) & 26.16$\pm$0.92 & 0.160$\pm$0.025 & 0.790$\pm$0.026 & 33.37$\pm$1.20 & 0.070$\pm$0.013 & 0.932$\pm$0.017 & 37.82$\pm$1.16 & 0.042$\pm$0.007 & 0.980$\pm$0.006 \\
\textbf{\method{}} ($\times 3$) & 29.57$\pm$1.08 & 0.108$\pm$0.019 & 0.871$\pm$0.021 & 36.70$\pm$1.30 & 0.048$\pm$0.010 & 0.973$\pm$0.008 & 39.40$\pm$1.11 & 0.035$\pm$0.006 & 0.985$\pm$0.004 \\
\textbf{\method{}} ($\times 6$) & 33.53$\pm$1.41 & 0.069$\pm$0.015 & 0.953$\pm$0.009 & 37.87$\pm$1.29 & 0.042$\pm$0.009 & 0.977$\pm$0.005 & 39.69$\pm$1.12 & 0.034$\pm$0.006 & 0.984$\pm$0.004 \\
\midrule
\multicolumn{10}{l}{\textit{Reconstruction with additional processing}} \\
GRS + FISTA-TV & 31.70$\pm$1.54 & 0.086$\pm$0.020 & 0.929$\pm$0.013 & 37.28$\pm$1.56 & 0.045$\pm$0.011 & 0.970$\pm$0.007 & 39.65$\pm$1.24 & 0.034$\pm$0.006 & 0.982$\pm$0.004 \\
GRS + FBP-UNet & 30.19$\pm$1.51 & 0.102$\pm$0.023 & 0.914$\pm$0.018 & 35.54$\pm$1.56 & 0.055$\pm$0.014 & 0.962$\pm$0.011 & 38.17$\pm$1.38 & 0.041$\pm$0.009 & 0.978$\pm$0.007 \\
GRS + LPD & 29.88$\pm$1.45 & 0.106$\pm$0.024 & 0.913$\pm$0.018 & 35.33$\pm$1.53 & 0.057$\pm$0.014 & 0.962$\pm$0.011 & 38.02$\pm$1.35 & 0.041$\pm$0.009 & 0.978$\pm$0.007 \\
\textbf{\method{} + FISTA-TV} & 34.24$\pm$1.38 & 0.064$\pm$0.014 & 0.949$\pm$0.006 & 38.31$\pm$1.17 & 0.040$\pm$0.007 & 0.974$\pm$0.004 & 40.12$\pm$0.99 & 0.032$\pm$0.005 & 0.983$\pm$0.003 \\
\textbf{\method{} + FBP-UNet} & 34.20$\pm$1.47 & 0.064$\pm$0.015 & 0.955$\pm$0.008 & 38.43$\pm$1.39 & 0.039$\pm$0.009 & 0.977$\pm$0.006 & 40.59$\pm$1.22 & 0.031$\pm$0.006 & 0.986$\pm$0.004 \\
\textbf{\method{} + LPD} & 34.06$\pm$1.45 & 0.065$\pm$0.015 & 0.955$\pm$0.008 & 38.37$\pm$1.39 & 0.040$\pm$0.009 & 0.977$\pm$0.006 & 40.59$\pm$1.23 & 0.031$\pm$0.006 & 0.986$\pm$0.004 \\
\textbf{\method{} + FBP-UNet (E2E)} & 35.77$\pm$1.20 & 0.053$\pm$0.010 & 0.960$\pm$0.005 & 39.52$\pm$1.13 & 0.035$\pm$0.006 & 0.979$\pm$0.004 & 41.20$\pm$1.07 & 0.028$\pm$0.004 & 0.986$\pm$0.003 \\
\bottomrule
\end{tabular*}
\endgroup\par
\vspace{1pt}
{\scriptsize Reconstruction combinations use the largest evaluated rate for the 30- and 60-view groups ($\times 6$, 180 and 360 target views) and $\times 3$ (270 target views) for the 90-view group. E2E: end to end.}\par
\end{table*}

\begin{table*}[tp]
\raggedright
\caption{Within-geometry parallel-beam comparisons for 120- and 180-view inputs across output query densities and reconstruction methods.}
\label{tab:sgrs_reorg_parallel_inr_dense}
\begingroup
\setlength{\tabcolsep}{3pt}
\renewcommand{\arraystretch}{1.0}
\fontsize{7}{8.2}\selectfont
\begin{tabular*}{\textwidth}{@{\extracolsep{\fill}}lcccccc}
\toprule
& \multicolumn{3}{c}{\shortstack{Input: 120 views\\($\rightarrow$240)}} & \multicolumn{3}{c}{\shortstack{Input: 180 views\\($\rightarrow$360)}} \\
\cmidrule(lr){2-4}\cmidrule(lr){5-7}
\textbf{Method} & \textbf{PSNR}$\uparrow$ & \textbf{NMSE}$\downarrow$ & \textbf{FSIM}$\uparrow$ & \textbf{PSNR}$\uparrow$ & \textbf{NMSE}$\downarrow$ & \textbf{FSIM}$\uparrow$ \\
\midrule
\multicolumn{7}{l}{\textit{Base comparisons across output densities}} \\
SCOPE & 36.83$\pm$0.73 & 0.047$\pm$0.005 & 0.980$\pm$0.002 & 38.09$\pm$0.65 & 0.040$\pm$0.004 & 0.987$\pm$0.001 \\
Spener & 37.77$\pm$0.89 & 0.042$\pm$0.006 & 0.982$\pm$0.003 & 39.56$\pm$0.83 & 0.034$\pm$0.010 & 0.990$\pm$0.002 \\
CoIL+ w/ GRS ($\times 2$) & 39.09$\pm$1.12 & 0.036$\pm$0.006 & 0.986$\pm$0.003 & 41.54$\pm$0.84 & 0.027$\pm$0.003 & 0.993$\pm$0.001 \\
\textbf{\method{}} ($\times 2$) & 40.10$\pm$0.96 & 0.032$\pm$0.005 & 0.989$\pm$0.002 & 42.27$\pm$0.77 & 0.025$\pm$0.003 & 0.994$\pm$0.001 \\
\midrule
\multicolumn{7}{l}{\textit{Reconstruction with additional processing}} \\
GRS + FISTA-TV & 41.05$\pm$1.17 & 0.029$\pm$0.005 & 0.988$\pm$0.003 & 43.68$\pm$0.96 & 0.021$\pm$0.003 & 0.995$\pm$0.001 \\
GRS + FBP-UNet & 40.45$\pm$1.23 & 0.031$\pm$0.006 & 0.987$\pm$0.003 & 42.91$\pm$0.95 & 0.023$\pm$0.003 & 0.994$\pm$0.001 \\
GRS + LPD & 40.31$\pm$1.21 & 0.032$\pm$0.006 & 0.987$\pm$0.004 & 42.77$\pm$0.96 & 0.024$\pm$0.003 & 0.994$\pm$0.001 \\
\textbf{\method{} + FISTA-TV} & 41.78$\pm$0.97 & 0.027$\pm$0.003 & 0.989$\pm$0.002 & 44.39$\pm$0.90 & 0.020$\pm$0.002 & 0.996$\pm$0.001 \\
\textbf{\method{} + FBP-UNet} & 42.09$\pm$1.03 & 0.026$\pm$0.004 & 0.991$\pm$0.002 & 44.45$\pm$0.92 & 0.019$\pm$0.002 & 0.996$\pm$0.001 \\
\textbf{\method{} + LPD} & 42.16$\pm$1.04 & 0.025$\pm$0.004 & 0.991$\pm$0.002 & 44.54$\pm$0.93 & 0.019$\pm$0.002 & 0.996$\pm$0.001 \\
\textbf{\method{} + FBP-UNet (E2E)} & 42.42$\pm$0.96 & 0.025$\pm$0.003 & 0.991$\pm$0.002 & 44.62$\pm$0.91 & 0.019$\pm$0.002 & 0.996$\pm$0.001 \\
\bottomrule
\end{tabular*}
\endgroup\par
\vspace{1pt}
{\scriptsize Image-domain methods directly reconstruct an image and have no projection upsampling rate. E2E: end to end.}\par
\end{table*}

\subsubsection{Comparison with per-object fitting for fan-beam and static CT}
\label{subsubsec:exp_single_instance}
Table~\ref{tab:sgrs_reorg_fan_inr} pairs a $\times 2$ task (Fan90$\rightarrow$Fan180) with a $\times 10$ task (Static45$\rightarrow$Static450) and compares \method{} with per-object fitting and downstream reconstruction pipelines.

\begin{figure*}[tp]
\setlength{\abovecaptionskip}{1pt}
\centering
\includegraphics[width=\textwidth]{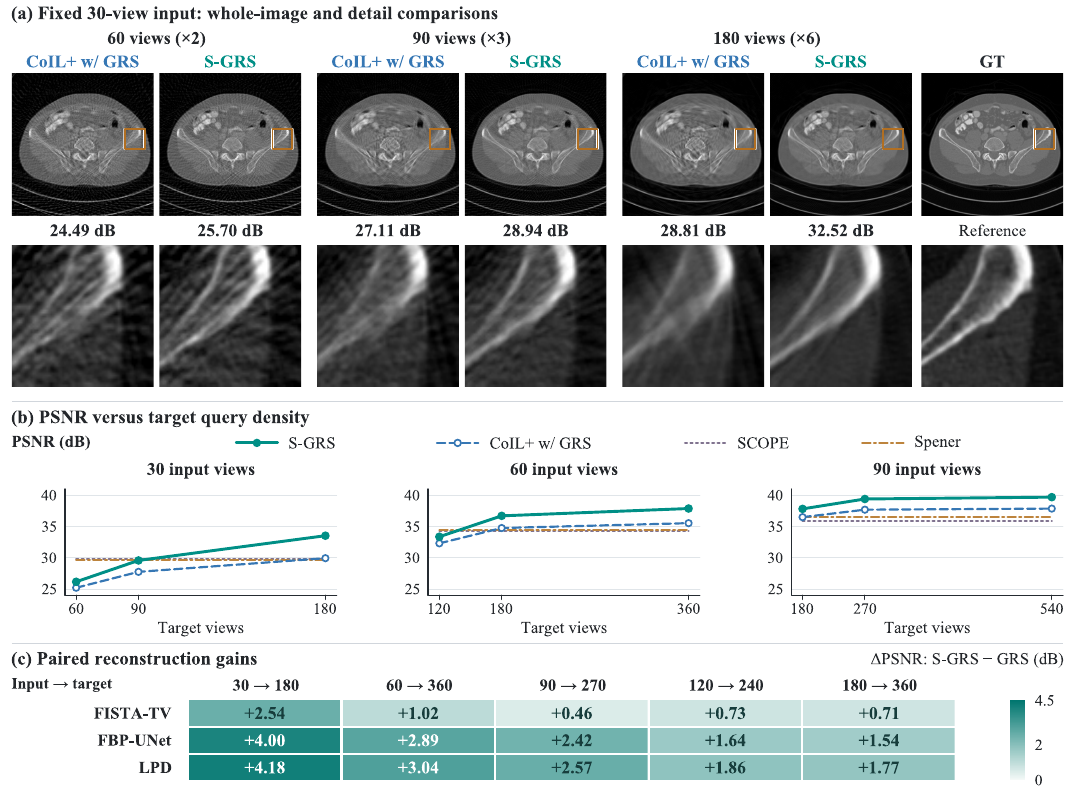}
\caption{Target query density and downstream reconstruction gains for parallel-beam completion (case L067, slice 301). (a) Fixed 30-view input, full reconstructions and enlarged details at 60/90/180 target views for CoIL+ w/ GRS and \method{}. (b) Mean reconstruction PSNR versus target view count for 30/60/90 input views, with SCOPE and Spener shown as references. (c) Mean paired PSNR gain of \method{} over GRS under FISTA-TV, FBP-UNet, and LPD reconstruction, for each evaluated input-to-target configuration.}
\label{fig:table56_visualization}
\end{figure*}

\method{} improves on CoIL w/ GRS in both tasks, and the margin grows with the completion factor: 0.60\,dB for Fan90$\rightarrow$Fan180 (31.10 vs.\ 30.50\,dB) and 3.0\,dB for Static45$\rightarrow$Static450 (37.58 vs.\ 34.57\,dB), where NMSE also drops from 0.061 to 0.043.
At $\times 2$, the neighboring observed views already constrain each target ray closely, so fitting the test object alone recovers it well; at $\times 10$ the projection field is far more underdetermined, and the prediction rule learned across training cases contributes correspondingly more, consistent with the parallel-beam sweep in Sec.~\ref{subsubsec:exp_density}.
\method{} obtains these gains in 0.069\,s and 0.681\,s per image, compared with 694\,s and 743\,s for per-object fitting (Sec.~\ref{subsec:exp_efficiency}).

The advantage carries over to downstream reconstruction (Table~\ref{tab:sgrs_reorg_fan_inr}(a.2)): \method{} improves on GRS under FISTA-TV, FBP-UNet, and LPD, reaching 39.55\,dB with FBP-UNet and 39.82\,dB with LPD, and E2E training gives the best result, 39.85\,dB, 2.01\,dB above GRS + FBP-UNet.
In Fig.~\ref{fig:table4_visualization}(a)--(b), the intensity profiles of \method{} track the reference more closely than those of GRS along the branching structure and the bone boundary, and Fig.~\ref{fig:table4_visualization}(c) shows that the paired PSNR gain is positive for every evaluated slice in all five comparisons.

\subsubsection{Input sparsity and target query density}
\label{subsubsec:exp_density}
Because prediction is defined on ray coordinates, the target sampling density is a property of the test-time query set $\mathcal Q_i$ rather than of the trained model.
For each input view count, one trained \method{} model is therefore queried at all evaluated target densities without retraining.
Tables~\ref{tab:sgrs_reorg_parallel_inr} and~\ref{tab:sgrs_reorg_parallel_inr_dense} evaluate parallel-beam completion from 30 to 180 input views at target densities of up to $\times 6$.

\noindent\textbf{Query Density and Artifact Suppression.}
With the measured input held fixed, querying denser target views improves the reconstruction.
For 30 input views, PSNR rises from 26.16\,dB at 60 target views ($\times 2$) to 33.53\,dB at 180 target views ($\times 6$), a gain of 7.37\,dB without any additional measurement, because a denser predicted sinogram reduces the angular undersampling that produces streak artifacts in FBP (Fig.~\ref{fig:table56_visualization}(a)).
SCOPE~\cite{wu2023scope} and Spener~\cite{tian2025spener} output the reconstructed image directly and have no projection upsampling rate, so they serve as fixed references (29.84 and 29.60\,dB at 30 views); \method{} exceeds both by 3.7\,dB or more when queried at 180 target views.

\noindent\textbf{Input Sparsity and Downstream Reconstruction.}
\method{} outperforms CoIL+ w/ GRS at every input count and target density in both tables.
The margin is largest when measurements are scarcest, 3.60\,dB at 30 input views, and narrows as the input becomes denser, to 0.73\,dB at 180 input views (42.27 vs.\ 41.54\,dB), consistent with the prediction rule learned across training cases contributing most where the measurements constrain the target least.
The FISTA-TV, FBP-UNet, and LPD combinations improve on their GRS counterparts in every configuration (Fig.~\ref{fig:table56_visualization}(c)), and E2E training gives the highest PSNR in every input group, reaching 35.77\,dB at 30 views, 41.20\,dB at 90 views, and 44.62\,dB at 180 views.

\begin{table*}[tp]
\raggedright
\caption{Multi-geometry input fusion and shared-model evaluation for Parallel180 reconstruction.}
\label{tab:sgrs_reorg_fusion_parallel}
\begingroup
\setlength{\tabcolsep}{2.3pt}
\renewcommand{\arraystretch}{1.08}
\fontsize{8}{9.5}\selectfont
\begin{tabular*}{\textwidth}{@{\extracolsep{\fill}}lrrrrrr@{}}
\toprule
\textbf{Input rays} & \textbf{Rays} & \shortstack{\textbf{Missing}\\\textbf{Projection L1}$\downarrow$} & \textbf{PSNR}$\uparrow$ & \textbf{NMSE}$\downarrow$ & \textbf{FSIM}$\uparrow$ & \textbf{Time (s)}$\downarrow$ \\
\midrule
\multicolumn{7}{@{}l}{\textbf{(a) Task-specific models (one checkpoint per input task)}} \\
$\mathrm{P90}$ & 66,240 & 0.0081$\pm$0.0013 & 37.78$\pm$1.19 & 0.042$\pm$0.008 & 0.979$\pm$0.006 & 0.078 \\
$\mathrm{F90}$ & 66,240 & 0.0092$\pm$0.0011 & 36.98$\pm$1.20 & 0.046$\pm$0.009 & 0.975$\pm$0.007 & 0.069 \\
$\mathrm{S45}$ & 180,000 & 0.0125$\pm$0.0016 & 35.67$\pm$1.26 & 0.054$\pm$0.011 & 0.969$\pm$0.008 & 0.125 \\
$\mathrm{P90+F90}$ & 132,480 & 0.0053$\pm$0.0005 & 38.31$\pm$1.05 & 0.040$\pm$0.006 & 0.983$\pm$0.005 & 0.109 \\
$\mathrm{P90+S45}$ & 246,240 & 0.0059$\pm$0.0006 & 38.15$\pm$1.07 & 0.040$\pm$0.007 & 0.982$\pm$0.005 & 0.106 \\
$\mathrm{F90+S45}$ & 246,240 & 0.0059$\pm$0.0007 & 37.34$\pm$1.12 & 0.044$\pm$0.008 & 0.980$\pm$0.006 & 0.101 \\
$\mathrm{P90+F90+S45}$ & 312,480 & 0.0048$\pm$0.0005 & 38.33$\pm$1.06 & 0.040$\pm$0.006 & 0.984$\pm$0.005 & 0.138 \\
\midrule
\multicolumn{7}{@{}l}{\textbf{(b) Shared multi-task model (one checkpoint for the seven listed inputs)}} \\
$\mathrm{P90}$ & 66,240 & \shortstack[r]{0.0083$\pm$0.0014\\[-1pt]\deltabad{\uparrow}{0.000157}} & \shortstack[r]{37.70$\pm$1.18\\[-1pt]\deltabad{\downarrow}{0.083}} & \shortstack[r]{0.043$\pm$0.008\\[-1pt]\deltabad{\uparrow}{0.0004}} & \shortstack[r]{0.979$\pm$0.006\\[-1pt]\deltabad{\downarrow}{0.0001}} & 0.083 \\
$\mathrm{F90}$ & 66,240 & \shortstack[r]{0.0072$\pm$0.0010\\[-1pt]\deltagood{\downarrow}{0.002062}} & \shortstack[r]{37.22$\pm$1.20\\[-1pt]\deltagood{\uparrow}{0.242}} & \shortstack[r]{0.045$\pm$0.008\\[-1pt]\deltagood{\downarrow}{0.0013}} & \shortstack[r]{0.977$\pm$0.006\\[-1pt]\deltagood{\uparrow}{0.0013}} & 0.082 \\
$\mathrm{S45}$ & 180,000 & \shortstack[r]{0.0089$\pm$0.0014\\[-1pt]\deltagood{\downarrow}{0.003573}} & \shortstack[r]{36.12$\pm$1.31\\[-1pt]\deltagood{\uparrow}{0.452}} & \shortstack[r]{0.051$\pm$0.011\\[-1pt]\deltagood{\downarrow}{0.0027}} & \shortstack[r]{0.971$\pm$0.008\\[-1pt]\deltagood{\uparrow}{0.0019}} & 0.077 \\
$\mathrm{P90+F90}$ & 132,480 & \shortstack[r]{0.0053$\pm$0.0006\\[-1pt]\deltagood{\downarrow}{0.000033}} & \shortstack[r]{38.33$\pm$1.06\\[-1pt]\deltagood{\uparrow}{0.023}} & \shortstack[r]{0.040$\pm$0.006\\[-1pt]\deltagood{\downarrow}{0.0001}} & \shortstack[r]{0.983$\pm$0.005\\[-1pt]\deltagood{\uparrow}{0.0002}} & 0.115 \\
$\mathrm{P90+S45}$ & 246,240 & \shortstack[r]{0.0058$\pm$0.0006\\[-1pt]\deltagood{\downarrow}{0.000158}} & \shortstack[r]{38.19$\pm$1.07\\[-1pt]\deltagood{\uparrow}{0.042}} & \shortstack[r]{0.040$\pm$0.007\\[-1pt]\deltagood{\downarrow}{0.0002}} & \shortstack[r]{0.983$\pm$0.005\\[-1pt]\deltagood{\uparrow}{0.0003}} & 0.111 \\
$\mathrm{F90+S45}$ & 246,240 & \shortstack[r]{0.0056$\pm$0.0007\\[-1pt]\deltagood{\downarrow}{0.000368}} & \shortstack[r]{37.53$\pm$1.11\\[-1pt]\deltagood{\uparrow}{0.187}} & \shortstack[r]{0.043$\pm$0.007\\[-1pt]\deltagood{\downarrow}{0.0010}} & \shortstack[r]{0.981$\pm$0.005\\[-1pt]\deltagood{\uparrow}{0.0012}} & 0.110 \\
$\mathrm{P90+F90+S45}$ & 312,480 & \shortstack[r]{0.0046$\pm$0.0005\\[-1pt]\deltagood{\downarrow}{0.000143}} & \shortstack[r]{38.41$\pm$1.06\\[-1pt]\deltagood{\uparrow}{0.085}} & \shortstack[r]{0.039$\pm$0.006\\[-1pt]\deltagood{\downarrow}{0.0004}} & \shortstack[r]{0.984$\pm$0.005\\[-1pt]\deltagood{\uparrow}{0.0003}} & 0.144 \\
\bottomrule
\end{tabular*}
\endgroup\par
\vspace{3pt}
{\footnotesize P90, F90, and S45 denote parallel-beam, fan-beam, and static CT inputs, respectively. Deltas in (b) are relative to the corresponding row in (a): \textcolor{deltaGreen}{\textbf{green = improvement}}, \textcolor{deltaRed}{\textbf{red = degradation}}. Arrows show the direction of change.}\par
\end{table*}

\begin{table*}[tp]
\raggedright
\caption{Multi-geometry input fusion and shared-model evaluation for Fan180 reconstruction.}
\label{tab:sgrs_reorg_fusion_fan}
\begingroup
\setlength{\tabcolsep}{2.3pt}
\renewcommand{\arraystretch}{1.08}
\fontsize{8}{9.5}\selectfont
\begin{tabular*}{\textwidth}{@{\extracolsep{\fill}}lrrrrrr@{}}
\toprule
\textbf{Input rays} & \textbf{Rays} & \shortstack{\textbf{Missing}\\\textbf{Projection L1}$\downarrow$} & \textbf{PSNR}$\uparrow$ & \textbf{NMSE}$\downarrow$ & \textbf{FSIM}$\uparrow$ & \textbf{Time (s)}$\downarrow$ \\
\midrule
\multicolumn{7}{@{}l}{\textbf{(a) Task-specific models (one checkpoint per input task)}} \\
$\mathrm{P90}$ & 66,240 & 0.0042$\pm$0.0006 & 31.20$\pm$1.13 & 0.090$\pm$0.016 & 0.896$\pm$0.020 & 0.079 \\
$\mathrm{F90}$ & 66,240 & 0.0058$\pm$0.0008 & 31.13$\pm$1.12 & 0.091$\pm$0.016 & 0.895$\pm$0.020 & 0.079 \\
$\mathrm{S45}$ & 180,000 & 0.0077$\pm$0.0009 & 31.03$\pm$1.15 & 0.092$\pm$0.017 & 0.895$\pm$0.020 & 0.148 \\
$\mathrm{P90+F90}$ & 132,480 & 0.0032$\pm$0.0003 & 31.14$\pm$1.11 & 0.091$\pm$0.016 & 0.895$\pm$0.019 & 0.107 \\
$\mathrm{P90+S45}$ & 246,240 & 0.0034$\pm$0.0004 & 31.18$\pm$1.12 & 0.090$\pm$0.016 & 0.897$\pm$0.019 & 0.101 \\
$\mathrm{F90+S45}$ & 246,240 & 0.0044$\pm$0.0006 & 31.09$\pm$1.12 & 0.091$\pm$0.016 & 0.895$\pm$0.020 & 0.102 \\
$\mathrm{P90+F90+S45}$ & 312,480 & 0.0029$\pm$0.0003 & 31.15$\pm$1.11 & 0.091$\pm$0.016 & 0.896$\pm$0.019 & 0.139 \\
\midrule
\multicolumn{7}{@{}l}{\textbf{(b) Shared multi-task model (one checkpoint for the seven listed inputs)}} \\
$\mathrm{P90}$ & 66,240 & \shortstack[r]{0.0041$\pm$0.0006\\[-1pt]\deltagood{\downarrow}{0.000119}} & \shortstack[r]{31.23$\pm$1.13\\[-1pt]\deltagood{\uparrow}{0.026}} & \shortstack[r]{0.090$\pm$0.016\\[-1pt]\deltagood{\downarrow}{0.0002}} & \shortstack[r]{0.897$\pm$0.020\\[-1pt]\deltagood{\uparrow}{0.0008}} & 0.084 \\
$\mathrm{F90}$ & 66,240 & \shortstack[r]{0.0056$\pm$0.0008\\[-1pt]\deltagood{\downarrow}{0.000189}} & \shortstack[r]{31.07$\pm$1.13\\[-1pt]\deltabad{\downarrow}{0.057}} & \shortstack[r]{0.091$\pm$0.016\\[-1pt]\deltabad{\uparrow}{0.0006}} & \shortstack[r]{0.893$\pm$0.020\\[-1pt]\deltabad{\downarrow}{0.0012}} & 0.085 \\
$\mathrm{S45}$ & 180,000 & \shortstack[r]{0.0058$\pm$0.0009\\[-1pt]\deltagood{\downarrow}{0.001911}} & \shortstack[r]{31.02$\pm$1.16\\[-1pt]\deltabad{\downarrow}{0.003}} & \shortstack[r]{0.092$\pm$0.017\\[-1pt]\deltabad{\uparrow}{0.0001}} & \shortstack[r]{0.894$\pm$0.020\\[-1pt]\deltabad{\downarrow}{0.0008}} & 0.080 \\
$\mathrm{P90+F90}$ & 132,480 & \shortstack[r]{0.0031$\pm$0.0003\\[-1pt]\deltagood{\downarrow}{0.000052}} & \shortstack[r]{31.15$\pm$1.11\\[-1pt]\deltagood{\uparrow}{0.009}} & \shortstack[r]{0.090$\pm$0.016\\[-1pt]\deltagood{\downarrow}{0.0001}} & \shortstack[r]{0.896$\pm$0.019\\[-1pt]\deltagood{\uparrow}{0.0003}} & 0.119 \\
$\mathrm{P90+S45}$ & 246,240 & \shortstack[r]{0.0032$\pm$0.0003\\[-1pt]\deltagood{\downarrow}{0.000151}} & \shortstack[r]{31.23$\pm$1.11\\[-1pt]\deltagood{\uparrow}{0.050}} & \shortstack[r]{0.090$\pm$0.016\\[-1pt]\deltagood{\downarrow}{0.0005}} & \shortstack[r]{0.898$\pm$0.019\\[-1pt]\deltagood{\uparrow}{0.0009}} & 0.113 \\
$\mathrm{F90+S45}$ & 246,240 & \shortstack[r]{0.0041$\pm$0.0005\\[-1pt]\deltagood{\downarrow}{0.000259}} & \shortstack[r]{31.11$\pm$1.12\\[-1pt]\deltagood{\uparrow}{0.018}} & \shortstack[r]{0.091$\pm$0.016\\[-1pt]\deltagood{\downarrow}{0.0001}} & \shortstack[r]{0.895$\pm$0.019\\[-1pt]\deltagood{\uparrow}{0.0002}} & 0.113 \\
$\mathrm{P90+F90+S45}$ & 312,480 & \shortstack[r]{0.0028$\pm$0.0003\\[-1pt]\deltagood{\downarrow}{0.000049}} & \shortstack[r]{31.15$\pm$1.11\\[-1pt]\deltagood{\uparrow}{0.004}} & \shortstack[r]{0.090$\pm$0.016\\[-1pt]\deltagood{\downarrow}{0.0001}} & \shortstack[r]{0.896$\pm$0.019\\[-1pt]\deltagood{\uparrow}{0.0002}} & 0.147 \\
\bottomrule
\end{tabular*}
\endgroup\par
\vspace{3pt}
{\footnotesize P90, F90, and S45 denote parallel-beam, fan-beam, and static CT inputs, respectively. Deltas in (b) are relative to the corresponding row in (a): \textcolor{deltaGreen}{\textbf{green = improvement}}, \textcolor{deltaRed}{\textbf{red = degradation}}. Arrows show the direction of change.}\par
\end{table*}

\subsection{Multi-Geometry Fusion and Shared Models}
\label{subsec:exp_fusion}

Because every measurement is identified by its ray coordinates in GRS, observations from different acquisition geometries share one coordinate domain.
This enables two capabilities: at inference time, \method{} aggregates complementary measurements from different scans of the same object, and during training, a single model learns from data pooled across acquisition geometries.
Tables~\ref{tab:sgrs_reorg_fusion_parallel} and~\ref{tab:sgrs_reorg_fusion_fan} systematically evaluate both capabilities across all seven combinations of Parallel90, Fan90, and Static45 for Parallel180 and Fan180 targets: task-specific models quantify the gains from complementary physical measurements, while a shared model demonstrates the benefits of pooled training across distinct scanner configurations.

\begin{table*}[tp]
\raggedright
\caption{Cross-target inference: the Parallel180 shared model queried at Fan180 without fine-tuning.}
\label{tab:sgrs_reorg_cross_target}
\begingroup
\setlength{\tabcolsep}{2.3pt}
\renewcommand{\arraystretch}{1.08}
\fontsize{8}{9.5}\selectfont
\begin{tabular*}{\textwidth}{@{\extracolsep{\fill}}lrrrr@{}}
\toprule
\textbf{Input rays} & \shortstack{\textbf{Missing}\\\textbf{Projection L1}$\downarrow$} & \textbf{PSNR}$\uparrow$ & \textbf{NMSE}$\downarrow$ & \textbf{FSIM}$\uparrow$ \\
\midrule
$\mathrm{P90}$ & \shortstack[r]{0.0105\\[-1pt]\deltabad{\uparrow}{0.006484}} & \shortstack[r]{31.41\\[-1pt]\deltagood{\uparrow}{0.186}} & \shortstack[r]{0.088\\[-1pt]\deltagood{\downarrow}{0.0019}} & \shortstack[r]{0.898\\[-1pt]\deltagood{\uparrow}{0.0015}} \\
$\mathrm{F90}$ & \shortstack[r]{0.0058\\[-1pt]\deltabad{\uparrow}{0.000171}} & \shortstack[r]{31.17\\[-1pt]\deltagood{\uparrow}{0.099}} & \shortstack[r]{0.090\\[-1pt]\deltagood{\downarrow}{0.0011}} & \shortstack[r]{0.895\\[-1pt]\deltagood{\uparrow}{0.0016}} \\
$\mathrm{S45}$ & \shortstack[r]{0.0059\\[-1pt]\deltabad{\uparrow}{0.000090}} & \shortstack[r]{31.19\\[-1pt]\deltagood{\uparrow}{0.166}} & \shortstack[r]{0.090\\[-1pt]\deltagood{\downarrow}{0.0018}} & \shortstack[r]{0.896\\[-1pt]\deltagood{\uparrow}{0.0022}} \\
$\mathrm{P90+F90}$ & \shortstack[r]{0.0036\\[-1pt]\deltabad{\uparrow}{0.000526}} & \shortstack[r]{31.26\\[-1pt]\deltagood{\uparrow}{0.104}} & \shortstack[r]{0.089\\[-1pt]\deltagood{\downarrow}{0.0011}} & \shortstack[r]{0.898\\[-1pt]\deltagood{\uparrow}{0.0018}} \\
$\mathrm{P90+S45}$ & \shortstack[r]{0.0034\\[-1pt]\deltabad{\uparrow}{0.000156}} & \shortstack[r]{31.38\\[-1pt]\deltagood{\uparrow}{0.157}} & \shortstack[r]{0.088\\[-1pt]\deltagood{\downarrow}{0.0016}} & \shortstack[r]{0.899\\[-1pt]\deltagood{\uparrow}{0.0013}} \\
$\mathrm{F90+S45}$ & \shortstack[r]{0.0043\\[-1pt]\deltabad{\uparrow}{0.000183}} & \shortstack[r]{31.18\\[-1pt]\deltagood{\uparrow}{0.072}} & \shortstack[r]{0.090\\[-1pt]\deltagood{\downarrow}{0.0008}} & \shortstack[r]{0.896\\[-1pt]\deltagood{\uparrow}{0.0011}} \\
$\mathrm{P90+F90+S45}$ & \shortstack[r]{0.0033\\[-1pt]\deltabad{\uparrow}{0.000440}} & \shortstack[r]{31.22\\[-1pt]\deltagood{\uparrow}{0.072}} & \shortstack[r]{0.090\\[-1pt]\deltagood{\downarrow}{0.0007}} & \shortstack[r]{0.897\\[-1pt]\deltagood{\uparrow}{0.0011}} \\
\bottomrule
\end{tabular*}
\endgroup\par
\vspace{3pt}
{\footnotesize All rows use the Parallel180 shared checkpoint of Table~\ref{tab:sgrs_reorg_fusion_parallel}(b) with every parameter frozen; only the query coordinates are changed to Fan180. Deltas are relative to the corresponding row of the Fan180 shared model, Table~\ref{tab:sgrs_reorg_fusion_fan}(b): \textcolor{deltaGreen}{\textbf{green = improvement}}, \textcolor{deltaRed}{\textbf{red = degradation}}. Values are means over the same ten evaluation images.}\par
\end{table*}

\begin{figure*}[tp]
\setlength{\abovecaptionskip}{1pt}
\centering
\includegraphics[width=\textwidth]{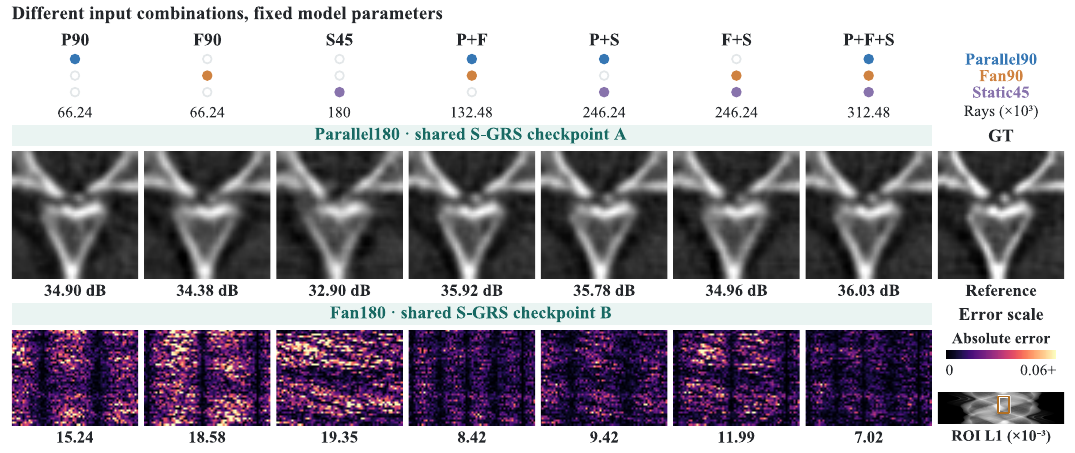}
\caption{Fixed-model prediction from different combinations of CT geometries (case L067, slice 1). The membership matrix gives the Parallel90, Fan90, and Static45 observations forming each input, with their ray counts. Top: Parallel180 reconstruction details and full-image PSNR from one shared checkpoint. Bottom: Fan180 projection absolute errors and the local mean error over a common odd-view region from a second shared checkpoint.}
\label{fig:table78_fusion}
\end{figure*}

\subsubsection{Fusion of same-object measurements}
Because the encoder combines complementary measurements directly during feature aggregation rather than averaging separately predicted sinograms (Sec.~\ref{subsec:method_training}), fusing multiple source geometries gives the neighborhood around each missing target ray access to rays sampled along different trajectories.
For Parallel180 (Table~\ref{tab:sgrs_reorg_fusion_parallel}(a)), adding F90 and S45 observations to P90 reduces Missing Projection L1 by over 40\% (from 0.0081 to 0.0048) and raises PSNR from 37.78 to 38.33\,dB; although the source ray count increases nearly fivefold (from 66,240 to 312,480), inference time remains below 0.14\,s (0.078 to 0.138\,s).

For Fan180 (Table~\ref{tab:sgrs_reorg_fusion_fan}(a)), the projection-domain gains are more pronounced than the image-domain changes: three-source fusion lowers Missing Projection L1 to 0.0029, while PSNR across all seven configurations stays within 0.2\,dB.
This narrow spread indicates that Fan180 reconstruction at this fixed target density is largely insensitive to the input combination, making Missing Projection L1 the more responsive indicator of fusion accuracy.
Fig.~\ref{fig:table78_fusion} makes this asymmetry visible on one slice: the Fan180 projection error drops from 15.24 to 7.02 ($\times 10^{-3}$) between the best single-source input and the three-source input, producing a visibly sparser error map, whereas the Parallel180 reconstruction detail changes more gradually.

\subsubsection{Prediction with a shared model}
A single shared checkpoint handles all seven input combinations for each target geometry (Tables~\ref{tab:sgrs_reorg_fusion_parallel}(b), \ref{tab:sgrs_reorg_fusion_fan}(b), and Fig.~\ref{fig:table78_fusion}).
For Parallel180, the shared model improves reconstruction quality in six of the seven configurations, raising F90-only and S45-only PSNR by 0.24 and 0.45\,dB over task-specific models and reaching 38.41\,dB on the three-source input, with only a $-0.08$\,dB change on P90-only.
This pattern reflects typical multi-task regularization: pooling training data across seven input combinations benefits sparser or more irregular inputs such as S45, while the already well-constrained P90 task trades a negligible margin of specialization.
For Fan180, the shared model reduces Missing Projection L1 across all seven inputs while keeping PSNR within the same narrow spread.

\begin{table*}[tp]
\raggedright
\caption{Test-time projection-estimation cost: \method{} versus the corresponding per-object fitting baseline.}
\label{tab:sgrs_reorg_timing_summary}
\begingroup
\setlength{\tabcolsep}{2.3pt}
\renewcommand{\arraystretch}{1.0}
\fontsize{8}{9.5}\selectfont
\begin{tabular*}{\textwidth}{@{\extracolsep{\fill}}llrrr@{}}
\toprule
\textbf{Configuration} & \textbf{Per-object baseline} & \textbf{Baseline (s)} & \textbf{\method{} (s)} & \textbf{Speedup} \\
\midrule
\multicolumn{5}{@{}l}{\textbf{(a) Cross-geometry conversion}} \\
Fan90$\rightarrow$Parallel180 & CoIL w/ GRS & 637 & 0.069 & $9.2\times10^{3}$ \\
Static45$\rightarrow$Parallel180 & CoIL w/ GRS & 652 & 0.125 & $5.2\times10^{3}$ \\
Static45$\rightarrow$Parallel720 & CoIL w/ GRS & 728 & 0.259 & $2.8\times10^{3}$ \\
Static45$\rightarrow$Fan720 & CoIL w/ GRS & 729 & 0.258 & $2.8\times10^{3}$ \\
\midrule
\multicolumn{5}{@{}l}{\textbf{(b) Within-geometry completion}} \\
Fan90$\rightarrow$Fan180 & CoIL w/ GRS & 694 & 0.069 & $1.0\times10^{4}$ \\
Static45$\rightarrow$Static450 & CoIL w/ GRS & 743 & 0.681 & $1.1\times10^{3}$ \\
Parallel30$\rightarrow$Parallel180 & CoIL+ w/ GRS & 518 & 0.051 & $1.0\times10^{4}$ \\
Parallel60$\rightarrow$Parallel360 & CoIL+ w/ GRS & 554 & 0.102 & $5.4\times10^{3}$ \\
Parallel90$\rightarrow$Parallel540 & CoIL+ w/ GRS & 560 & 0.154 & $3.6\times10^{3}$ \\
Parallel120$\rightarrow$Parallel240 & CoIL+ w/ GRS & 598 & 0.093 & $6.4\times10^{3}$ \\
Parallel180$\rightarrow$Parallel360 & CoIL+ w/ GRS & 725 & 0.142 & $5.1\times10^{3}$ \\
\bottomrule
\end{tabular*}
\endgroup\par
\vspace{3pt}
{\footnotesize Time is per-image test-time projection estimation on the same NVIDIA RTX 4090 GPU; for the per-object baseline, this includes fitting the prediction network to the test object's measurements. Each row is drawn from the corresponding configuration in Tables~\ref{tab:sgrs_reorg_fan_cross_inr}, \ref{tab:sgrs_reorg_static_cross}, \ref{tab:sgrs_reorg_fan_inr}, \ref{tab:sgrs_reorg_parallel_inr}, and~\ref{tab:sgrs_reorg_parallel_inr_dense}.}\par
\end{table*}

\begin{table*}[tp]
\raggedright
\caption{Geometry-configuration, encoder-block, and neighborhood-policy ablations.}
\label{tab:sgrs_reorg_ablation}
\begingroup
\setlength{\tabcolsep}{2.3pt}
\renewcommand{\arraystretch}{1.08}
\fontsize{8}{9.5}\selectfont
\begin{tabular*}{\textwidth}{@{\extracolsep{\fill}}>{\raggedright\arraybackslash}p{44mm}ccccccc@{}}
\toprule
\textbf{Encoder block} & \textbf{Metric} & \shortstack{\textbf{Inner}\\\textbf{residual}} & \textbf{Softmax} & \shortstack{\textbf{Peak Alloc.}\\\textbf{(GiB)}$\downarrow$} & \shortstack{\textbf{Projection}\\\textbf{L1}$\downarrow$} & \textbf{PSNR}$\uparrow$ & \textbf{NMSE}$\downarrow$ \\
\midrule
\multicolumn{8}{@{}l}{\textbf{(a) Encoder geometry configuration (360-slice training subset, epoch 25)}} \\
PointConv+FFN & GRS-Euc. & -- & -- & 12.48 & 0.0513$\pm$0.0130 & 28.98$\pm$0.86 & 0.116$\pm$0.016 \\
PointConv+FFN & Calibrated & -- & -- & 11.50 & 0.0406$\pm$0.0060 & 29.57$\pm$0.90 & 0.108$\pm$0.016 \\
\midrule
\multicolumn{8}{@{}l}{\textbf{(b) Encoder-block variants (full training set, epoch 50)}} \\
Double PointConv & Calibrated & No & Yes & 21.38 & 0.0087$\pm$0.0011 & 36.88$\pm$1.20 & 0.047$\pm$0.009 \\
Double PointConv & Calibrated & Yes & Yes & 21.40 & 0.0087$\pm$0.0010 & 36.96$\pm$1.21 & 0.046$\pm$0.009 \\
Channel-Separable Cardinal Basis & Calibrated & Yes & Yes & 12.45 & 0.0089$\pm$0.0014 & 36.69$\pm$1.23 & 0.048$\pm$0.009 \\
Channel-Separable Cardinal Basis & Calibrated & Yes & No & 12.45 & 0.0103$\pm$0.0017 & 36.85$\pm$1.22 & 0.047$\pm$0.009 \\
\textbf{Cardinal Basis (\method{})} & Calibrated & Yes & No & 7.13 & 0.0092$\pm$0.0011 & 36.98$\pm$1.20 & 0.046$\pm$0.009 \\
\midrule
\multicolumn{8}{@{}l}{\textbf{(c) Encoder neighborhood policy (full training set, epoch 5; $K_{\mathrm d}=6$ fixed)}} \\
Cardinal Basis (KNN, $K_{\mathrm e}=12$) & Calibrated & Yes & No & 7.13 & 0.0160$\pm$0.0021 & 33.94$\pm$1.21 & 0.066$\pm$0.012 \\
Cardinal Basis (Radius, $R=1.4$) & Calibrated & Yes & No & 9.01 & 0.0206$\pm$0.0010 & 33.90$\pm$1.21 & 0.066$\pm$0.012 \\
Cardinal Basis (Radius, $R=1.6$) & Calibrated & Yes & No & 9.01 & 0.0151$\pm$0.0022 & 33.62$\pm$1.19 & 0.068$\pm$0.013 \\
\bottomrule
\end{tabular*}
\endgroup\par
\vspace{3pt}
{\footnotesize Peak allocation is measured by \texttt{torch.cuda.max\_memory\_allocated} during one FP32 training step (batch size 1, 4096 query rays, forward, backward, and AdamW) on an RTX 4090. Panel (a) compares geometry configurations including distance, filling, and density calibration.}\par
\end{table*}

Sharing is not limited to the input side.
Because the decoder is conditioned on target-ray coordinates rather than on a fixed output array, nothing in the trained parameters commits them to one output arrangement, and the same checkpoint can be queried at a target geometry absent from training.
Table~\ref{tab:sgrs_reorg_cross_target} tests this directly by freezing the Parallel180 shared checkpoint and querying it at Fan180 coordinates with no Fan180 supervision or fine-tuning: the transferred model exceeds the Fan180 shared model in PSNR for all seven inputs (by 0.07 to 0.19\,dB), with corresponding gains in NMSE and FSIM.

The asymmetry between the two targets explains this result.
Under identical inputs and ray budgets, Parallel180 reconstructions exceed Fan180 by 4.6 to 7.3\,dB across Tables~\ref{tab:sgrs_reorg_fusion_parallel} and~\ref{tab:sgrs_reorg_fusion_fan}, whereas Fan180 varies by only about 0.2\,dB across all seven input combinations: Parallel180 is the more informative target, while Fan180 is limited by its own sampling rather than by the available observations.
Training against the more demanding target therefore elicits a finer representation of the continuous GRS projection field, enabling the frozen model to keep Missing Projection L1 within 17\% of the Fan180 shared model on six of the seven inputs while delivering slightly better reconstructions.
Overall, one set of parameters handles seven single- and multi-geometry input configurations and transfers zero-shot to an unseen target geometry, without geometry-specific branches, rebinning, or a retrained output head---both capabilities following directly from the shared ray-coordinate interface.

\subsection{Test-Time Efficiency}
\label{subsec:exp_efficiency}

Test-time cost is the most direct advantage of replacing per-object fitting with supervised projection learning.
A per-object GRS solver must optimize a coordinate network from scratch for every test slice, whereas \method{} predicts the target projections of an unseen object in a single feed-forward pass with fixed parameters.
Table~\ref{tab:sgrs_reorg_timing_summary} compares the test-time projection-estimation cost on every evaluated conversion and completion configuration, with all timings measured on the same NVIDIA RTX 4090 GPU.

\noindent\textbf{Orders-of-Magnitude Acceleration.}
Per-object GRS fitting requires 518 to 743\,s per image (roughly 9 to 12 minutes), whereas \method{} answers the same queries in 0.051 to 0.681\,s, up to $1.0\times10^{4}$ times faster.
For Fan90-to-Parallel180 conversion, the time falls from 637\,s to 0.069\,s, a $9.2\times10^{3}$-fold speedup, and the within-geometry Fan90-to-Fan180 and Parallel30-to-Parallel180 completions exceed $10^{4}$.
Even the slowest configuration, Static45-to-Static450 with $\times 10$ angular upsampling, finishes in 0.681\,s, more than $10^{3}$ times faster than per-object fitting.

\noindent\textbf{Volume-Level Cost and Scaling.}
At the volume level the gap becomes decisive: for the 560 slices of case L067, Fan90-to-Parallel180 projection estimation takes about four days with per-object GRS fitting but about 40\,s with \method{}.
The cost of \method{} is set by the number of queried rays and the size of the observation set rather than by the convergence of an optimization, and because the observations are encoded once per slice and geometry-dependent quantities are precomputed for a given acquisition, it delivers sub-second per-slice estimation without any per-case optimization.

\subsection{Ablation Studies}
\label{subsec:exp_ablation}

Table~\ref{tab:sgrs_reorg_ablation} examines our core architectural choices on Fan90-to-Parallel180 conversion.

\noindent\textbf{Ray Coordinate Metric.}
Table~\ref{tab:sgrs_reorg_ablation}(a) shows that the scale-calibrated offset of Eq.~\eqref{eq:ray_nu} outperforms uncalibrated Euclidean GRS coordinates, lowering Projection L1 from 0.0513 to 0.0406 and raising PSNR from 28.98 to 29.57\,dB, verifying the benefit of scale calibration.

\noindent\textbf{Encoder Convolution Operator.}
Table~\ref{tab:sgrs_reorg_ablation}(b) evaluates continuous convolution operators.
Our cardinal-basis convolution matches the accuracy of the PointConv-style blocks, reaching the highest PSNR (36.98\,dB) with the lowest peak memory among the evaluated variants (7.13\,GiB).

\noindent\textbf{Encoding-Neighborhood Policy.}
Table~\ref{tab:sgrs_reorg_ablation}(c) compares neighbor selection strategies.
A fixed-neighbor policy (KNN, $K_{\mathrm e}=12$) achieves the highest PSNR (33.94\,dB) with the lowest memory footprint (7.13\,GiB vs.\ 9.01\,GiB for radius search), providing a fixed neighbor count and predictable cost across irregular ray distributions.

\FloatBarrier
\section{Conclusion}
\label{sec:conclusion}

CT systems acquire projections under diverse geometries, yet supervised projection networks compute on the view--detector grid of a single geometry and therefore can neither convert projections between geometries nor fuse measurements acquired in different ones.
We have presented \method{}, a supervised framework that learns a shared projection predictor directly in Generalized Radon Space (GRS), where every measurement is identified by the physical coordinates of its ray.
A cardinal-basis continuous convolution encodes the irregular observed rays without regridding, and a measurement-anchored local implicit decoder predicts the projection value at any target ray.
Because the acquisition geometry enters only through ray coordinates, within-geometry completion, cross-geometry conversion, and multi-geometry fusion become the same observation-to-query operation, and the differentiable predictor can be trained end to end with downstream reconstruction networks.
Experiments on parallel-beam, fan-beam, and static CT show that \method{} achieves lower projection errors than regular-grid supervised networks and higher reconstruction quality than per-object GRS fitting, while reducing test-time estimation from about ten minutes to under a second per image; end-to-end training with a reconstruction network further raises PSNR by up to 2.3\,dB.
A trained model also generalizes without retraining to unseen input view counts far more robustly than regular-grid networks, while one checkpoint per target geometry serves seven single- and multi-geometry input combinations and transfers to an unseen target geometry without fine-tuning.

Our future work aims at one model that serves any scanner.
The checkpoints reported here are trained on a fixed set of acquisition geometries, and their neighborhood scales are read off each scanner's known detector and view spacing.
If the model instead inferred these scales from the measured rays and were trained across diverse geometries, a single set of parameters could take projections from any acquisition and return the whole projection field, from which any desired scan is obtained by querying its rays.

\end{document}